\PassOptionsToPackage{dvipsnames,table}{xcolor}
\documentclass[manuscript,screen,nonacm]{acmart}

\AtBeginDocument{%
  }

\usepackage{wrapfig}
\usepackage{nicefrac}
\usepackage{soul}
\usepackage{xcolor}
\usepackage{booktabs}
\usepackage{tabularx}
\usepackage{amsmath}

\newcommand{\G}{{\mathcal{G}}}
\newcommand{\Pa}{\mathrm{Pa}}
\newcommand{\gap}{\Delta}
\newcommand{\pp}{\,pp}
\newcommand{\cutcell}{\cellcolor{gray!13}}

\begin{document}

\title{Fairness Labels on Synthetic Tables: The Causal Graph Sets the Price of Parity}

\author{Steven Golob}
\authornote{Corresponding author.}
\email{golobs@uw.edu}
\affiliation{%
  \institution{University of Washington Tacoma}
  \country{USA}
}
\author{Sikha Pentyala}
\affiliation{%
  \institution{University of Washington Tacoma}
  \country{USA}
}
\author{Martine De Cock}
\affiliation{%
  \institution{University of Washington Tacoma}
  \country{USA}
}

\begin{abstract}
An organization that cannot share sensitive records can share a synthetic table instead, and recent causal generators let the publisher make this release fair by cutting edges of the graph the generator follows, as DECAF introduced for one GAN. The property travels with the table: every model trained on the release inherits the fairness, and the people those models decide about do too. But the publisher chooses the graph and declares which features are admissible once, for every downstream use, and nothing in the table records those choices or what accuracy the cut spent. How costly such a cut is, what sets its price, and what the fairness label on a table claims to a recipient who will never see the real records are therefore open, and matter to anyone who will be scored by a model trained on a release. We carry DECAF's cut to CTGAN, to a causal diffusion model and to the tabular foundation model TabPFN (the first causal fairness cuts for the latter two families), and to four differentially private marginal generators, three of which choose their own structure. We test all eight on 11 real datasets about people. To separate the graph's cost from the generator's, and the fairness a cut buys from the fairness lost accuracy alone would have bought, we introduce two checks that use only the publisher's real records: an \emph{oracle} that prices a graph and an admissibility declaration before any generator runs, and a \emph{placebo} that asks whether a release closes more gap than scrambling a growing share of its labels would. A mortgage case study ties these questions to who is approved for a loan, and the paper argues for a fairness label that carries the graph, the admissibility declaration and the matched-noise comparison.
\end{abstract}


\maketitle

\section{Introduction}
\label{sec:intro}

A mortgage lender wants an external team to build a loan-approval model, but privacy obligations keep its records inside the lender. So it shares a synthetic table of artificial applications that reproduce the real ones' statistics, the \emph{release}. Since its 2026 amendment, the EU AI Act lets a provider process special categories of personal data to correct bias only if ``synthetic or anonymised data'' cannot serve (Art.~4a) \cite{euaiact2024}. The lender also wants the release to be fair, so that a model trained on it does not deny applicants because of their race or sex. We measure unfairness by a model's \emph{parity gap}, the difference between two groups' approval rates on real applicants, in percentage points (pp): at 10\pp, the model approves 10 more of every 100 applicants in one group than in the other. A fairness property built into the release reaches every model trained on it and every person those models decide about, yet only the publisher, who holds the real records, can check it. Critics argue that fair synthetic data can shield model owners from scrutiny \cite{bogachov2026fair} and give false confidence about whom a dataset represents \cite{whitney2024real}. What a fair release delivers to real people, and at what cost, must therefore be settled before release; we ask it of the causal method.

\begin{wrapfigure}{r}{0.46\textwidth}
  \vspace{-.2em}
  \centering
  \includegraphics[width=0.46\textwidth]{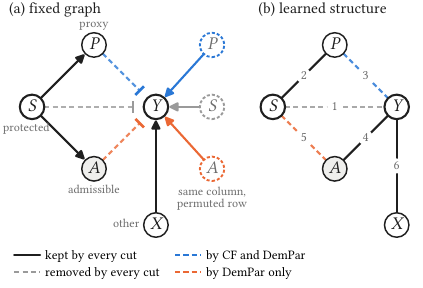}
  \vspace{-1.6em}
  \caption{\textbf{A cut re-points the outcome's inputs in a fixed graph and refuses links in a learned one.} $S$ protected, $P$ proxy, $A$ admissible, $X$ another feature, $Y$ outcome (in lending: race, neighbourhood, debt-to-income, approval). (a) A fixed-graph generator keeps every edge out of $S$, and $Y$ reads each cut parent from a permuted row (dotted). (b) A generator that learns its structure proposes links in its own order (numbers), and the cut refuses those the definition forbids, so DemPar refuses $S$--$A$ here instead of $A\to Y$.}
  \label{fig:cuts}
  \vspace{-1.0em}
\end{wrapfigure}

DECAF \cite{vanbreugel2021decaf} gives that method. Its generator follows a causal graph of the table's features and produces each column from that column's parents. To make the release fair, the publisher cuts edges into the outcome that carry a protected attribute's influence: when the outcome is drawn, each cut parent is replaced by a draw from its marginal (Figure~\ref{fig:cuts}a). Fairness through unawareness (FTU) cuts only the edge from the protected attribute to the outcome, conditional fairness (CF) every parent that carries its influence outside a declared admissible set (such as income and debt-to-income ratio for a loan), and demographic parity (DemPar) every parent that carries it at all. DECAF proves that with the right graph, an exact generator and an optimal recipient, the recipient's predictions on real people satisfy the definition. DECAF was tested on one GAN; PreFair and PrivCI \cite{pujol2023prefair,ghahramanpour2026privci} apply a comparable rule to the marginals a DP generator measures, and we know of no study that carries one cut across generator families.

\begin{figure}[t]
  \centering
  \includegraphics[width=\textwidth]{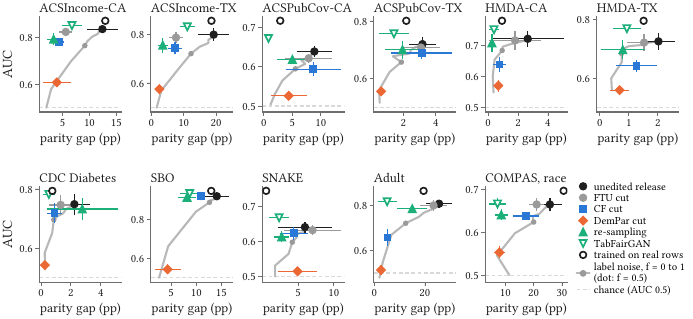}
  \caption{\textbf{Dataset by dataset, the DemPar cut lands on or below the label-noise curve, while re-sampling and TabFairGAN usually land above it.} Each panel plots the recipient's AUC against its parity gap on real held-out people, for the one binary attribute TabFairGAN targets per table (sex except for race on COMPAS; random forest; means over the four fixed-graph generators or TabFairGAN's WGAN, 5 seeds, 95\% intervals). Grey curve: a growing share of the unedited release's labels scrambled (dot: half); an edit above and to the left closes more gap than noise of its AUC cost. Ring: random forest on real rows with every column; dashed: chance.}
  \label{fig:tradeoff}
\end{figure}

We carry DECAF's cut to CTGAN \cite{xu2019ctgan}, a causal diffusion model and the tabular foundation model TabPFN \cite{hollmann2025tabpfn}, which follow the publisher's graph, and to four differentially private (DP) marginal generators: MST, PrivBayes and PrivSyn \cite{mckenna2021mst,zhang2014privbayes,zhang2021privsyn}, which choose their own structure (Figure~\ref{fig:cuts}b), and private-PGM \cite{mckenna2019graphical}, which we give the publisher's graph. \emph{On 11 real datasets and every generator, the DemPar cut buys its parity the way label noise does.} On the Adult census data, on which DECAF was demonstrated, the fixed-graph generators bring the gap between men's and women's positive-decision rates from 26 to 3\pp, and the recipient's AUC from 0.81 to 0.51 (near chance); scrambling labels until the AUC falls as far closes almost the same gap. Pooled over datasets and generators, noise of equal cost closes as much gap as the cut, and at least three quarters as much in every family (Figure~\ref{fig:tradeoff}). On most datasets the cut closes the gap by accepting fewer people from the favoured group while the other group gains almost nothing (\S\ref{sec:whopays}).

The cost turns on three things: the graph, which decides which predictive relationships become impermissible; the data, which decides how costly removing them is; and the generator, which decides how the missing dependences show up in the release. On the graph: a DemPar cut must remove every outcome parent tied to the protected attribute, and sex, race and age sit near the top of a real causal graph, so in the graphs we drew for our datasets (the \emph{main graphs}) it removes nearly 9 of every 10 parents of the outcome, and 8 of 10 in sparser discovered graphs. This was foreseen: \citet{kusner2017counterfactual} warn that ``in many problems there will be few, if any, observables which are not descendants of protected demographic factors'', \citet{chiappa2019path} objects to averaging over such descendants as the cut does, and \citet{nilforoshan2022causal} prove that when race affects an admissions test score, path-specific fairness admits on age alone. Parity costs classifiers accuracy too \cite{hardt2016equality,menon2018cost,zhao2019inherent}, and a causal constraint's cost can be split across pathways \cite{plecko2025tradeoffs}, but the most accurate parity and counterfactually fair classifiers keep every feature and adjust the best model's scores when they may read the protected attribute \cite{chzhen2020fair,xian2023fair,zhou2024counterfactual}: a cut does the opposite, at release time, for every model. Fair generators report this trade only against their own unedited release: DECAF's DemPar cut lowers the AUROC on Adult from 0.78 to 0.67 \cite[Table~2]{vanbreugel2021decaf}, a fair diffusion generator calls its 15-point AUC deficit ``the price of demographic parity'' \cite{nagesh2026fairdiffusevqvae}, a learning-analytics benchmark finds DECAF the best balance of privacy and fairness but low in accuracy \cite{liu2025synthetic}, and a Royal Society report calls DECAF's removal of every contaminated feature extreme and leaves open the fairness of models trained on fair synthetic data \cite{jordon2022synthetic}. None asks how much of the gap lost accuracy alone would have closed. Classifier fairness has such baselines \cite{zliobaite2015relation,hort2021fairea}; we know of none for a fair synthetic release, nor whether its cost belongs to the graph or to the generator.

We answer with two checks that need only the real data. The \emph{oracle}, a random forest on the real records with only the parents a cut leaves the outcome, is the best case of DECAF's guarantee: it costs about as much AUC as the diffusion and TabPFN releases lose (\S\ref{sec:forecast}), so a publisher facing a costly release should revisit the declaration, not the generator. The \emph{placebo}, label noise of the same accuracy cost (\S\ref{sec:yardstick}), measures what an edit buys beyond lost accuracy: matched on decisions, CF beats it by a point and DemPar by half, re-sampling \cite{krchova2023strong} by 2.5\pp{} and TabFairGAN \cite{rajabi2022tabfairgan} by 4\pp. For one binary attribute, FairPFN \cite{robertson2025fairpfn} and the mitigators of \citet{angelozzi2026where} match or beat the cuts (\S\ref{sec:benchmarks}). No graph correct about the data lowers DemPar's price much (\S\ref{sec:variants}), and the families part only where a missing edge means something different to them (\S\ref{sec:families}).

If the graph and the declaration set the price, the decision that matters is which edges to call unfair: the admissibility question classifier fairness has argued over without settling \cite{hardt2016equality,kleinberg2018algorithmic,lipton2018does,wachter2021bias}. A classifier's builder can leave this to deployment; a causal generator answers it at release, for every recipient, and nothing in the table records the answer. Our mortgage case study (\S\ref{sec:case}) runs three defensible declarations: none closes more of the gaps it targets than noise of the same cost, and at the lenders' own approval rate the one that follows fair-lending law leaves Hispanic applicants' gap open, because they differ from other applicants in the very underwriting factors it admits.

\paragraph{Contributions.} (1) Causal fairness cuts for diffusion and foundation-model generators, and for four DP marginal generators, three of which choose their own structure (\S\ref{sec:ports}). (2) On 11 real datasets and every generator, the graph and the declaration set the DemPar cut's price before any generator runs, and that price buys about the parity label noise of the same cost buys (\S\ref{sec:results}--\S\ref{sec:graph}). (3) Two checks for a synthetic release that need only the real data: the \emph{oracle} (\S\ref{sec:forecast}) and the \emph{placebo} (\S\ref{sec:yardstick}). (4) What a fairness claim on a synthetic release should carry (\S\ref{sec:policy}).
\section{Cuts, graphs, and what they promise}
\label{sec:cuts}

\subsection{A cut is an edit to the generator's graph}
\label{sec:cutdef}

A table has a protected attribute $S$, an outcome $Y$, and other features $X$. A causal generator in the style of DECAF follows a directed acyclic graph $\G$ and draws each column $V$ from a learned conditional $\hat p(V\mid \Pa_\G(V))$ in topological order; $Y$ is a sink in every graph we use. A \emph{cut} is a set $C\subseteq \Pa_\G(Y)$ whose edges into $Y$ are severed at generation time: when $Y$ is drawn, each parent in $C$ is replaced by an independent draw from its own marginal, and the parents in $K=\Pa_\G(Y)\setminus C$ are kept. Following DECAF's Corollaries 1 to 3, the three fairness definitions differ only in $C$. Let $A\subseteq X$ be the admissible features, allowed to carry $S$'s influence. Then
\begin{align*}
C_{\textsc{ftu}} &= \{S\}\cap\Pa_\G(Y), \\
C_{\textsc{cf}} &= \{B\in\Pa_\G(Y)\setminus A \;:\; B \not\perp_\G S \mid A\}, \\
C_{\textsc{dempar}} &= \{B\in\Pa_\G(Y) \;:\; B \not\perp_\G S\},
\end{align*}
where $\perp_\G$ is d-separation in $\G$. FTU removes the direct edge; CF removes every parent outside $A$ still tied to $S$ once the admissible features are known; DemPar removes every parent tied to $S$ at all, which is CF with an empty $A$ (DECAF's Corollary~3). A parent can be tied to $S$ through a shared cause, and conditioning on an admissible feature can tie $S$ to a parent otherwise independent of it, so CF's cut need not sit inside DemPar's (App.~\ref{app:graphs}). CF here means conditional fairness $\hat Y\perp S\mid A$ \cite{kamiran2013quantifying,corbettdavies2017algorithmic}, not counterfactual fairness.

DECAF's Proposition 1 says what a cut buys. If $\G$ is the true graph, the generator samples the cut distribution exactly, and the recipient fits the Bayes-optimal predictor on the release, the predictor reads only $K$, the parents the cut leaves $Y$, and its predictions on real people satisfy the definition. Each condition can fail in practice \cite[App.~B]{vanbreugel2021decaf}, but the statement locates the decision: once $C$ is chosen, the cut's effect on real people is the effect of predicting $Y$ from $K$ alone, which \S\ref{sec:forecast} measures. The cuts promise observational quantities, decision rates that do not depend on $S$ at all (DemPar) or among people with the same admissible features (CF); App.~\ref{app:cf} relates them to counterfactual and path-specific fairness \cite{kusner2017counterfactual,chiappa2019path,nabi2018fair,zhang2018fairness}, relative to a graph whose causal reading of sex or race is itself disputed \cite{hu2020sex}.

Other fair generators train adversarially against $S$ (FairGAN, CFGAN \cite{xu2018fairgan,xu2019cfgan}), add a parity penalty (TabFairGAN \cite{rajabi2022tabfairgan}), guide a diffusion model toward balanced outcomes \cite{yang2025balanced}, constrain the outcomes drawn \cite{abroshan2024imposing}, or constrain which marginals a DP generator measures (PreFair, PrivCI \cite{pujol2023prefair,ghahramanpour2026privci}). \emph{Re-sampling} \cite{krchova2023strong} edits a release after generation: each disadvantaged-group person receives the outcome probability of the advantaged-group person at the same rank, so the rates match while each group's ordering is kept (weight $\lambda\in[0,1]$; $\lambda=1$ unless stated). Only DECAF's cut and PreFair's constraint express a fairness definition as an edit to the generator's graph, which is what lets one definition be carried from generator to generator. Classifier pre-processing suppresses $S$, relabels outcomes or reweighs rows \cite{kamiran2012data,feldman2015certifying,calmon2017optimized,johndrow2019algorithm}. A fair edit thus removes what carries $S$, changes outcomes, or repairs values: the cuts are of the first kind, re-sampling and outcome-moving generators of the second, and none of the generators we study is of the third (\S\ref{sec:dpceiling}).

\subsection{Every cut declares which paths are admissible}
\label{sec:admissibility}

Each non-protected feature ends up in one of three positions: \emph{admissible}, so any gap it induces is accepted (as a lender accepts approval differences that follow differences in debt-to-income ratio); a \emph{proxy}, whose path from $S$ to $Y$ is judged to launder $S$ (as many would judge a neighbourhood variable in lending); or \emph{protected} itself. FTU treats every feature as admissible; CF writes the declaration down feature by feature. DemPar's constraint $\hat Y\perp S$ mentions no admissible set, yet a generator can enforce it only by removing features' dependence on $S$, so it makes an inadmissibility call for every parent $S$ reaches and leaves that call unstated. The release records none of these calls.

Classifier fairness has debated where such features belong without settling it, as it has debated which criterion to meet, since when base rates differ no imperfect score can be both calibrated within groups and balanced in its errors \cite{kleinberg2017inherent,chouldechova2017fair}. \citet{hardt2016equality} show that whether using a feature correlated with the group is discriminatory cannot be decided from the joint distribution; \citet{kleinberg2018algorithmic} that a decision maker who values equity still does best to estimate outcomes as accurately as possible and express the preference in the rule; \citet{lipton2018does} that reaching parity without the group forces a model to treat correlated features as proxies; and \citet{grgichlaca2018beyond} that restricting a classifier to the features people judge fair costs accuracy. On the other side, \citet{wachter2021bias} argue that metrics which take a feature's distribution as given preserve past inequality, and recommend conditional demographic disparity, which we report for every CF release. Causal fairness gives the declaration a formal home in resolving variables \cite{kilbertus2017avoiding} and admissible attributes \cite{salimi2019capuchin}. Our results do not depend on which side is right; they concern when the call is made. A classifier's builder can revisit it for each use, while a causal generator makes it once, at release, for every recipient.

\section{Carrying the cut to four generator families}
\label{sec:ports}

DECAF applies its cut to a GAN with one sub-network per column, but nothing in the cut needs a GAN, and on tabular data GANs are no longer the strongest generators: diffusion models reproduce real tables more closely \cite{kotelnikov2023tabddpm,zhang2024tabsyn}, marginal generators are the most accurate under differential privacy \cite{tao2021benchmarking}, and tabular foundation models generate tables without training \cite{ma2024tabpfgen,hollmann2025tabpfn}. We carry the cut to all three families, and to CTGAN as a second GAN; the diffusion and foundation-model versions are, to our knowledge, the first causal fairness cuts for those families.\footnote{Code: \url{https://github.com/steveng9/CausalFairnessInSDG}.} Four generators are given the publisher's graph (\S\ref{sec:directed}); MST, PrivBayes and PrivSyn choose their own, and private-PGM measures the marginals the publisher's graph names (\S\ref{sec:undirected}).

\subsection{Generators given the graph: re-point the outcome's inputs}
\label{sec:directed}

DECAF draws each column from its parents in $\G$ in topological order, and cuts by giving $Y$'s conditional, for each parent in $C$, that column's value from a randomly permuted row, while the kept parents ($K$) keep their own values. The cut changes only $Y$'s inputs, and the release keeps every edge out of $S$ (Figure~\ref{fig:cuts}a). Any generator built from per-column conditionals $\hat p(V\mid\Pa_\G(V))$ can take this cut. Our four \emph{fixed-graph generators} are DECAF's own GAN, run from the maintained DECAF package, and three ports that keep DECAF's graph, order and permutation and change only how each conditional is fit: a \emph{CTGAN} port using CTGAN's one-hot representation and training \cite{xu2019ctgan}, a \emph{diffusion} port that fits a small conditional denoising diffusion model to each column \cite{ho2020ddpm} (a joint model such as TabDDPM has no input that belongs to one edge), and a \emph{TabPFN} port that trains nothing: for each column, TabPFN receives the real training rows as context, with the column's parents as features, and returns the probabilities the generator samples from \cite{tugnoli2026improving}. DECAF's GAN and the CTGAN and diffusion ports have private versions trained with DP-SGD \cite{abadi2016dpsgd,xie2018dpgan}; the TabPFN port has none, since its context is the real table.

\subsection{Generators that choose their structure: refuse the dependence}
\label{sec:undirected}

MST, PrivBayes and PrivSyn take no graph. Each chooses, under DP, which low-order marginals of the real table to measure (2-way marginals along a tree for MST, each column's conditional given a few parents for PrivBayes, a set of 2-way marginals for PrivSyn) and generates a table consistent with the noisy measurements \cite{mckenna2021mst,zhang2014privbayes,zhang2021privsyn}. Following PreFair and PrivCI \cite{pujol2023prefair,ghahramanpour2026privci}, the cut acts on that choice: a candidate link is refused if it would create a dependence the definition forbids (for FTU a link between $S$ and $Y$, for DemPar any link connecting $S$ to $Y$, for CF any such link by a path avoiding $A$). The rule treats each link as undirected (so it applies to PrivBayes's directed network too), and reads only the declaration and the structure already chosen, never the data. Which link is refused depends on the order in which the generator proposes them, so a DemPar release may lose $A$'s dependence on $S$ where a fixed-graph generator would lose $Y$'s dependence on $A$ (Figure~\ref{fig:cuts}b).

Where the structure comes from also changes what a missing edge means. A generator given the graph fits $\hat p(Y\mid K,C)$ on real rows and averages it over shuffled values of $C$; a refused dependence is never measured and is filled with independence given the measured neighbours (\S\ref{sec:hiddenu} shows a world in which this decides the result). To separate this from the choice of structure, we also run private-PGM \cite{mckenna2019graphical}, MST's estimation step, on the 2-way marginals along the publisher's graph minus the cut edges, so a marginal generator uses the publisher's graph.

\subsection{Testbed}
\label{sec:testbed}

We use 11 real datasets: census income and public health coverage from the 2018 American Community Survey for California and Texas, through folktables' ACSIncome and ACSPublicCoverage \cite{ding2021retiring}; mortgage applications from the 2018 register lenders file under the Home Mortgage Disclosure Act (HMDA) for the same two states \cite{ffiec2018hmda}; the CDC Diabetes Health Indicators \cite{cdc2017diabetes}; an extract of the Survey of Business Owners (SBO) and SNAKE, an extract of the Current Population Survey; and Adult and COMPAS \cite{becker1996adult,angwin2016machinebias}, for comparison with earlier work. Each dataset is subsampled to 50{,}000 rows and split 70/30 into training and held-out rows the generators never see; every column is categorical.

Each dataset has three role splits, each a declaration of the protected attributes, the admissible set $A$ and the outcome. The first is the declaration a practitioner would likely make (PreFair's for Adult and COMPAS \cite{pujol2023prefair}, the Equal Credit Opportunity Act's prohibited bases for HMDA); the other two vary which attributes are protected and how broad $A$ is, giving 43 dataset--attribute cases. Each dataset has one \emph{main graph} drawn from domain knowledge, used unless noted; the outcome has 4 to 16 parents (App.~\ref{app:graphs} draws two in full). Each edge states a causal claim from the domain (for census income, the status-attainment model of sociology \cite{blau1967american}; for lending, the factors an underwriter reads), not every association in the data. Protected attributes are roots, except age (CDC Diabetes), veteran status (SBO) and disability (public coverage). DECAF used discovered graphs \cite{vanbreugel2021decaf}; we draw ours, as a publisher would, since the admissibility declaration is a judgment on the graph. Our conclusions do not rest on the main graphs being right: edited graphs, graphs discovered with Fast Greedy Equivalence Search (FGES) \cite{ramsey2017fges}, and a bound over every graph correct about the data give DemPar the same verdict (\S\ref{sec:variants}). Every generator runs with 5 seeds, the DP generators at $\varepsilon\in\{1,10,1000\}$ with $\delta=10^{-9}$ and at $\varepsilon\in\{0.1,0.3,3,100\}$ in dedicated batches; about 14{,}500 releases.

The recipient trains a random forest on the release; one-hot logistic regression and gradient boosting are refit on the same releases. We record the recipient's AUC on the real held-out people and, for each protected attribute binarised at its majority value, the parity gap at a 0.5 threshold. For CF we also record the \emph{conditional gap} within strata of $A$ averaged by size, which is the conditional demographic disparity of \citet{wachter2021bias}.

\section{The yardstick: label noise of equal cost}
\label{sec:yardstick}

Any edit that removes information about $Y$ narrows the gap between groups' decision rates, whether or not the information had anything to do with $S$: a model that knows less moves fewer people from the base rate, and at a fixed threshold that pushes both groups toward the same decision. So a cut that closes 8\pp{} of gap has shown little until we know how much an edit that only removes information would close at the same cost.

Let $\tilde D_0$ be the unedited release for one generator, dataset, role split and seed, and let $\hat\pi$ be its outcome base rate. The \emph{placebo} release $\tilde D_f$ replaces each row's outcome, with probability $f\in[0,1]$, by a fresh draw from $\mathrm{Bernoulli}(\hat\pi)$ independent of everything else. The recipient trains on $\tilde D_f$ and scores the real held-out people, giving AUC $a(f)$ and parity gap $\gap(f)$; ten levels of $f$ trace a curve from the unedited release to a model that has learned nothing. An edited release $E$ costs the recipient $c_E=a_0-a_E$ of AUC and closes $d_E=\gap_0-\gap_E$ of gap, where $a_0$ and $\gap_0$ come from the recipient trained on the unedited release of the same cell; the placebo at level $f$ costs $c(f)=a(0)-a(f)$ and closes $d(f)=\gap(0)-\gap(f)$. The placebo of equal cost is the $f^\ast$ with $c(f^\ast)=c_E$, by linear interpolation, and the gap $E$ closes \emph{beyond noise} is
\begin{equation*}
\beta_E \;=\; d_E \;-\; d(f^\ast).
\end{equation*}
Positive $\beta_E$: the edit closed more gap than random information loss of the same cost. We report $\beta_E$ in pp with 95\% bootstrap intervals over 43 cases. The noise is a placebo in the sense of the \emph{active placebo} of clinical trials, a control that reproduces a treatment's side effect (lost accuracy) without its action.

The noisy release's outcome probability is $(1-f)\,p(x)+f\hat\pi$, an increasing function of the clean $p(x)$, so a perfect recipient would rank people exactly as before; a real one loses AUC by fitting noisier labels, and every score contracts toward $\hat\pi$. An edit that matches the placebo has done what contraction toward the base rate does, the effect \citet{zliobaite2015relation} observed for a classifier whose threshold moves: ``the gap shrinks, [which] is not due to a better fairness of the classifier''. How much noise an edit is matched with depends on the recipient: logistic regression and gradient boosting lose little AUC to label noise, while the random forest fits the scrambled labels and loses five times as much. Macro-F1 counts the decisions that move and is lost about equally by all three, so we report both measures (App.~\ref{app:yardstick} adds accuracy).

Fairness--accuracy frontiers compare interventions with each other \cite{corbettdavies2017algorithmic}; the placebo adds the point an edit with no fairness intent reaches. For classifiers, \citeauthor{zliobaite2015relation} divides a gap by the largest possible at its acceptance rate, and \citet{hort2021fairea} replace a growing share of a model's predictions with the majority label, finding that 15\% of published mitigations trade worse. Our placebo acts on the release's training labels, passes through the recipient's training as any edit does, and is matched to each edit's own cost. Only the publisher can run it.

\section{Demographic parity at the price of noise}
\label{sec:results}

\subsection{Against noise of equal cost}
\label{sec:againstnoise}

\begin{figure}[t]
  \centering
  \includegraphics[width=\textwidth]{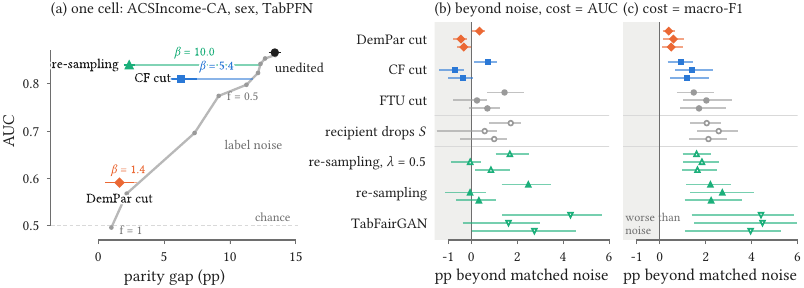}
  \caption{\textbf{Demographic parity buys its fairness with accuracy; edits that move outcome rates do better.} (a) One cell of Figure~\ref{fig:tradeoff}, enlarged: California census income, sex, TabPFN port, first declaration, random forest, 5 seeds with 95\% intervals. The grey curve scrambles a growing share $f$ of labels (dots: ten levels); each edit's horizontal distance to the curve, at its own AUC, is $\beta$. (b, c) $\beta$ pooled over generators and cases, 95\% bootstrap intervals over 43 cases, for the three recipients (top to bottom), placebo matched on AUC (b) or macro-F1 at the threshold (c). Grey band: worse than noise. Re-sampling moves each group's outcome probabilities the share $\lambda$ of the way to the most-accepted group's ($\lambda=1$ unless marked); TabFairGAN is scored only on the attribute it targets (165 cells).}
  \label{fig:yardstick}
\end{figure}

We start with one cell: California census income, sex, TabPFN port, first declaration. Trained on the unedited release, the random forest accepts men and women at rates 13\pp{} apart (Figure~\ref{fig:yardstick}a). The DemPar cut removes 9 of income's 10 parents and keeps only age, so both groups' scores bunch near the base rate: it closes 12\pp{} for 0.27 AUC, and scrambling labels until the forest loses as much AUC closes 10\pp. The CF cut keeps the four admitted features (class of worker, occupation, education, hours worked) and removes the six parents that carry sex, race or Hispanic origin outside them: it closes 7\pp{} for 0.06 AUC, against under 2\pp{} for noise of that cost, because what it removed was aimed at the gap. Re-sampling removes no feature; it gives each woman in the release the outcome probability of the man at her rank, and closes 11\pp{} for 0.03 AUC.

This cell is more favourable to CF than most. Pooled over all generators and cases (Figure~\ref{fig:yardstick}b,c), DemPar closes about 6\pp{} for 0.15 AUC, and whichever recipient and cost measure we use, noise closes all but half a point. Within each family, noise reproduces at least three quarters of DemPar's gap (App.~Table~\ref{tab:yardfamily}). So a DemPar release gives about the fairness, at the price, of the unedited release with a random share of its labels scrambled. CF closes about 4\pp{} for 0.05 AUC; in decisions it closes about a point more than noise of its cost, in AUC the lead depends on the recipient (\S\ref{sec:yardstick}).

Edits that change which outcomes the release gives to which group do better than either cut: re-sampling closes about 5\pp{} for 0.02 AUC and TabFairGAN about as much on the attribute its penalty targets for 0.01 AUC (\S\ref{sec:benchmarks}): 2.5 and 4\pp{} more than noise of their cost. Dropping $S$ alone closes about 3\pp{} for almost no AUC, 2\pp{} more than its placebo. The cuts fall behind because they remove the outcome's inputs, while re-sampling and TabFairGAN move its values (\S\ref{sec:dpceiling}).

Figure~\ref{fig:tradeoff} draws the same comparison dataset by dataset, in the absolute terms a recipient sees, for the one binary attribute TabFairGAN's penalty acts on (sex on ten datasets, race on COMPAS). The DemPar cut lands on the noise curve or below it, furthest below on SNAKE, where the state of residence it keeps predicts race and citizenship, so the cut removes the outcome's other inputs and keeps a proxy. CF lands near the curve on most datasets, and re-sampling and TabFairGAN usually land above and to its left, though re-sampling widens the gap for sex on CDC Diabetes. FairPFN replaces the recipient's model instead of editing the release, so there is no release to scramble, and it appears only in Table~\ref{tab:benchmarks}.

\subsection{Who pays}
\label{sec:whopays}

Contraction toward the base rate also decides who pays for the smaller gap. On the eight datasets with a minority-positive outcome, DemPar lowers the favoured group's acceptance rate by about 10\pp{} and the other's by under 1\pp; CF lowers the favoured group's by about 7\pp{} and leaves the other unchanged. In the census income data, DemPar lowers men's share predicted to earn above \$50{,}000 from 38 to 19\%, women's from 25 to 16\%. On HMDA and SNAKE, with majority-positive outcomes, the direction reverses. Re-sampling raises both groups' rates to the most-accepted's, the other's by about 10\pp. Closing a gap by lowering the favoured group without raising the other is \emph{levelling down} \cite{mittelstadt2024unfairness,zietlow2022leveling}. A cut does it at release time, so every model trained on it inherits it.

\subsection{Why demographic parity is expensive}
\label{sec:dpceiling}

The DemPar cut removes every parent of $Y$ tied to $S$. In the main graphs $S$ is an ancestor of nearly 9 in 10 of the outcome's parents: the cut removes about 11 of 12, against 7 for CF and 2 for FTU, and with its survivors the oracle (\S\ref{sec:forecast}) reaches an AUC of 0.58 against 0.80 with every parent. The status-attainment model of sociology \cite{blau1967american} draws schooling and occupation as effects of sex, race and origin, and the records agree (occupation predicts sex with an AUC of 0.73 in the California census income data). A parent can also be cut through a cause it shares with $S$: in the CDC Diabetes data, age causes education and income, both protected, so DemPar removes age too, leaving diabetes no parent at all. A model left with so little signal pulls every score toward the base rate, as the placebo does.

Can demographic parity be had for less? Not by cutting edges: the best set with no parent tied to any protected attribute reaches an AUC of 0.63 (\S\ref{sec:variants}). Keeping more takes a different edit. CF keeps the admitted features and trades demographic parity for parity within strata of them. Re-sampling and TabFairGAN move outcomes instead \cite{abroshan2024imposing}, as the most accurate fair predictors do \cite{xian2023fair,zhou2024counterfactual}, but their parity runs through the features that carry $S$: retrained without the protected columns, the recipient on a re-sampled release closes nearly as much of the gap as when it reads them, by learning that features common in the less-accepted group predict the outcome more often than the record says. Repairing the parents' values, removing the part of an applicant's income that sex explains instead of income itself, would keep the most; path-specific counterfactual fairness and the feature repairs of pre-processing do this \cite{chiappa2019path,kusner2017counterfactual,feldman2015certifying,johndrow2019algorithm}, and none of the generators we study does (\S\ref{sec:conclusion}).

\begin{wraptable}{r}{0.55\textwidth}
  \vspace{-\intextsep}
  \small
  \caption{\textbf{A model fit to the real records with only the parents a cut leaves the outcome predicts what each release delivers.} Means over 43 dataset--attribute cases, 5 seeds; random forest recipient; the oracle uses no generator, so it does not depend on the family. Across 85 cases, the within-cut oracle--release correlation is about 0.9 for the diffusion and TabPFN ports, 0.7 to 0.9 for DECAF's GAN and CTGAN, and 0.9 in gap but 0.2 to 0.4 in AUC for the marginal generators. CF removes about 7 of the outcome's 12 parents on average, DemPar 11.}
  \label{tab:oracle}
  \centering
  \begin{tabular}{@{}lrr@{\hspace{1.0em}}rr@{}}
\toprule
 & \multicolumn{2}{c}{CF cut} & \multicolumn{2}{c}{DemPar cut} \\
\cmidrule(lr){2-3}\cmidrule(l){4-5}
generator & AUC & gap (pp) & AUC & gap (pp) \\
\midrule
oracle on real records & 0.06 & 4.4 & 0.24 & 8.8 \\
\addlinespace
DECAF's GAN & 0.08 & 7.8 & 0.16 & 10.5 \\
CTGAN port & 0.05 & 3.5 & 0.15 & 5.9 \\
diffusion port & 0.09 & 5.4 & 0.23 & 7.4 \\
TabPFN port & 0.10 & 4.7 & 0.26 & 7.3 \\
marginal (own graph) & 0.03 & 3.5 & 0.07 & 4.0 \\
\bottomrule
\end{tabular}

\end{wraptable}

\section{The graph or the generator?}
\label{sec:graph}

When a fair release costs accuracy, the publisher needs to know whether a better generator would cost less, or whether the cost was fixed when the graph and the declaration were written down. We separate the two with a model that involves no generator, then ask whether a different graph would cost less.

\subsection{The oracle separates the graph's cost from the generator's}
\label{sec:forecast}

By DECAF's Proposition~1 (\S\ref{sec:cutdef}), an optimal recipient of an exact cut release predicts $Y$ from the parents the cut leaves, $K$, and from nothing else. The \emph{oracle} fits that model without a generator: a random forest on the real training rows using only $K$, scored on the real held-out people. What it loses is what the graph and the declaration cost; whatever a release loses beyond it is the generator's doing.

Table~\ref{tab:oracle} compares each cut's effect on the oracle with its effect on the releases. The diffusion and TabPFN ports match the oracle in both AUC and gap, and on most datasets a cut that costs the oracle more AUC costs these releases about as much more: the DemPar cut costs the oracle 0.24 AUC, the diffusion port 0.23 and the TabPFN port 0.26. The marginal generators follow in the gap they close but not in the AUC they lose: DemPar costs them 0.07 AUC, a third of the oracle's price, because their cut refuses only the dependences their own structure would have measured.

So for a generator that follows its graph, the accuracy a cut costs and the gap it closes are set by the graph and the declaration; a more faithful generator of the same kind would lose the same accuracy, not less. The publisher can therefore state this price, and others argue over it, when the declaration is made, and read a release's departure from the oracle as what the generator itself changed (App.~Figure~\ref{fig:oracle} plots every case).

\subsection{Same data, same generator, different graph}
\label{sec:variants}

If the graph sets the price, a publisher might hope to lower it with a different graph. But the graph also sets how every other column is generated: without the arrows from $S$ into the features, the recipient's model learns that income says nothing about sex, and then meets real applicants whose incomes still differ by sex. We test between the main graphs and this extreme two ways: keeping the data and the fixed-graph generators unchanged and varying only the graph (first role split, 5 seeds; Figure~\ref{fig:toy}b--f, App.~Table~\ref{tab:variants}), and bounding from the real data alone what any graph correct about the data gives DemPar.

The variant that should help DemPar most removes every \emph{proxy edge} from $S$ into a feature other than $Y$. On nine datasets the DemPar cut then costs almost nothing (an AUC of 0.73 against 0.55 on the main graphs) but leaves about 7 of the 10\pp{} real gap, where the main graphs leave 3, because the real features still carry the arrows the generator no longer draws. In CDC Diabetes and SBO the cut still removes nearly every parent, because age causes a protected attribute. Graphs discovered by FGES at two densities (4 to 5 outcome parents) leave DemPar the same AUC as the main graphs and the same tie with noise, so that tie does not come from our drawing dense graphs.

No graph correct about the data escapes this price by much. The best DemPar cut any such graph allows is the best predictor of $Y$ from features independent of $S$, a bound that needs no generator. A greedy search that admits features only while no protected attribute is predicted above an AUC of 0.55 \cite{feldman2015certifying} finds sets of about 2 features with an oracle AUC of 0.63, against 0.58 for the DemPar cut on the main graphs and 0.80 for every parent (Table~\ref{tab:bound}, App.~\ref{app:bound}); against label noise of the same AUC cost, it closes about 1.5\pp{} more gap and the main-graph cut about 2\pp, within the noise. The best graph moves DemPar a short way along the noise curve, not off it: a sparser graph lowers the price only by declaring weak dependences absent, and the search also surfaces dependences the main graphs miss (App.~\ref{app:bound}), which a correct graph would still have to cut.

\section{The cuts against published methods}
\label{sec:benchmarks}

\begin{table}[t]
  \caption{\textbf{For one binary attribute, published methods do at least as well as the cuts.} Lower gaps are fairer; shaded cells are the cuts. (A) Our protocol: random forest recipient, AUC and parity gap on real held-out people, binary attribute TabFairGAN targets per split (11 datasets, 5 seeds); cuts and re-sampling average four fixed-graph generators. (B) The protocol of \citet{angelozzi2026where}: XGBoost recipient applying each mitigator to the unedited release, accuracy and statistical parity difference; 1{,}972 cells (first role split, $\varepsilon\in\{1000,\infty\}$).}
  \label{tab:benchmarks}
  \small
  \begin{tabular}{@{}lrr@{\hspace{2.2em}}lrr@{}}
    \toprule
    \multicolumn{3}{@{}l}{A. Fair releases and FairPFN} & \multicolumn{3}{l}{B. Mitigators applied by the recipient \cite{angelozzi2026where}} \\
    & AUC & gap (pp) & & acc.\ (\%) & gap (pp) \\
    \midrule
    unedited release & 0.75 & 11.0 & XGBoost, unedited release & 78.7 & 9.4 \\
    \cutcell FTU cut & \cutcell 0.74 & \cutcell 7.8 & \quad + reweighing & 78.6 & 7.4 \\
    \cutcell CF cut & \cutcell 0.67 & \cutcell 5.1 & \quad + disparate impact remover & 78.6 & 9.4 \\
    \cutcell DemPar cut & \cutcell 0.56 & \cutcell 3.0 & \quad + learned fair representations & 70.1 & 5.3 \\
    re-sampling & 0.73 & 4.7 & \quad + exponentiated gradient & 78.6 & 7.6 \\
    TabFairGAN, weight per split & 0.77 & 4.1 & \quad + grid search reduction & 78.7 & 9.5 \\
    \quad its unedited WGAN & 0.78 & 8.7 & \quad + reject option classification & 76.2 & 6.5 \\
    FairPFN, real rows as context & 0.74 & 5.0 & \quad + equalized odds post-processing & 77.6 & 6.3 \\
    FairPFN, unedited TabPFN release & 0.73 & 6.0 & \quad + calibrated equalized odds & 77.4 & 10.5 \\
    \quad random forest on real rows & 0.79 & 8.6 & \cutcell FTU / CF / DemPar cut, no mitigator & \cutcell 78.6 / 78.0 / 75.3 & \cutcell 8.4 / 8.1 / 7.1 \\
    \bottomrule
  \end{tabular}
\end{table}

Table~\ref{tab:benchmarks} places the cuts next to published methods. In block A, on the one binary attribute TabFairGAN \cite{rajabi2022tabfairgan} targets per split, TabFairGAN tuned per split halves its WGAN's gap, to 4\pp{} at 0.77 AUC, and FairPFN \cite{robertson2025fairpfn} given the real rows reaches 5\pp{} at 0.74; CF reaches that gap only at 0.67, and DemPar goes further, to 3\pp{} at 0.56. TabFairGAN needed the tuning: at its published weight it turns its WGAN's 1\pp{} gap for sex on SNAKE into 62\pp, and we chose each weight from the gap inside the release, computable by the publisher. In block B, a recipient who applies reweighing or exponentiated-gradient reduction to the unedited release matches the CF and DemPar gaps at its accuracy, and equalized-odds post-processing beats DemPar's gap at about 2 points more accuracy.

So for one binary attribute and a recipient willing to mitigate, published methods match or beat the cuts. The cuts' advantages lie elsewhere: they act on several protected attributes at once and honour an admissible set (TabFairGAN and FairPFN do not); their property ships with the table, so a recipient who does nothing still receives it; and the fixed-graph generators have private versions, while FairPFN reads the real data every time it predicts. Whether these are worth the AUC the cuts give up (about 0.1 for CF, 0.2 for DemPar) is the publisher's call, and by \S\ref{sec:forecast} the graph and the declaration set most of that price before any generator runs.

\section{Where the generator families part}
\label{sec:families}

The families deliver the same cut wherever a missing edge means the same thing, and there the oracle predicts what each release delivers (\S\ref{sec:forecast}). Three places mark the limits of our main claim: two follow, and App.~\ref{app:families} adds a third, CTGAN's conditional vector, which feeds every column's network a category of a randomly chosen column, so the DemPar release depends on $S$ through a channel the graph does not have, and closes less of the gap than noise of the same cost.

\begin{figure}[t]
  \centering
  \includegraphics[width=\textwidth]{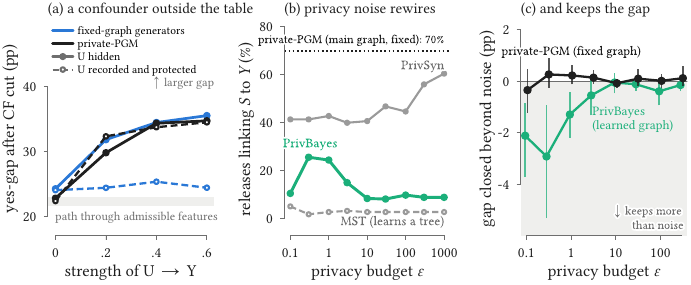}
  \caption{\textbf{The families part where a missing edge means different things.} (a) Simulated world (\S\ref{sec:hiddenu}): unrecorded $U$ depends on $S$, shapes the admissible features and affects $Y$ with the strength on the $x$-axis. Each generator trains on 10{,}000 rows with $U$ hidden (solid) or recorded and protected (dashed) and the CF cut; a model trained on the release scores 10{,}000 new people, and the top half get a yes. Yes-gap is the groups' difference in that share, 5 seeds. Blue: three fixed-graph generators (DECAF's graph with logistic column conditionals, and the diffusion and TabPFN ports); black: private-PGM. (b) Share of unedited releases whose learned structure links $S$ directly to $Y$; private-PGM measures the main graph, which has that link in 70\% of cases at every $\varepsilon$. (c) Gap privacy noise closes beyond label noise of equal AUC cost, each release against its $\varepsilon=1000$ twin, 95\% intervals; grey band: noise keeps more gap than privacy would.}
  \label{fig:families}
\end{figure}

\subsection{When a confounder is outside the table}
\label{sec:hiddenu}

Every graph leaves variables out, and an unrecorded confounder of the admissible features changes what a CF release delivers. In a world we built this way (App.~\ref{app:world}), with an unrecorded $U$ that depends on $S$, shapes the admissible features and affects $Y$, every generator's CF release leaves a yes-gap that grows with $U$'s effect to about 35\pp{} while CF's own check stays near zero (Figure~\ref{fig:families}a). Recording and protecting $U$ closes about 11\pp{} of that gap for the fixed-graph generators but not for private-PGM: App.~\ref{app:families} gives the mechanism, which turns on how each family drops an edge. \citet{kilbertus2019sensitivity} and \citet{schroder2024causal} bound how unmeasured confounding pushes a predictor trained on real data from causal fairness; a release's answer also depends on how the generator drops an edge.

\subsection{When privacy noise rewires a learned graph}
\label{sec:privacy}

Privacy is the usual reason to release synthetic data, and the most accurate DP generators choose their structure from noisy statistics \cite{tao2021benchmarking}. That noise can add the very edge a cut removes. PrivBayes links a protected attribute directly to the outcome in about a quarter of its releases at $\varepsilon\le1$, against 9\% at $\varepsilon=1000$, with the same number of edges, so the link replaces another (Figure~\ref{fig:families}b); MST rarely links the two. A direct link adds about 8\pp{} to the real gap, close to the whole gap of a typical unedited release (10\pp), and the release's accuracy does not reveal it: on the California census data, the releases that gained it doubled the men-women gap from 5 to 10\pp{} at an unchanged AUC of 0.80. Against label noise of the same AUC cost, PrivBayes's privacy noise keeps about 2\pp{} more of the gap at $\varepsilon\le1$, a difference gone by $\varepsilon=10$ (Figure~\ref{fig:families}c); private-PGM behaves like label noise at every budget, and PrivSyn moves the other way, linking the two less often under privacy. Earlier work found DP synthesizers shrink or enlarge minority subgroups \cite{ganev2022robin} and that DP image GANs cannot keep utility, privacy and fairness together \cite{cheng2021fake}; here the mechanism is a single edge. So where a generator learns its structure, the privacy guarantee itself can change what a release delivers, and the publisher should report whether the released structure links $S$ to $Y$ (\S\ref{sec:policy}). App.~\ref{app:privacy} adds that a tighter budget does not undo a cut, that the cuts leave each generator's membership-inference exposure as it was, and that privacy and fairness pull against each other only in the audit.

\section{Case study: the admissibility call in mortgage lending}
\label{sec:case}

Return to the lender of the introduction, whose external team trains its approval model on the release. In our 2018 HMDA samples from California and Texas, lenders approved 77 of every 100 Black applicants against 86 of every 100 Asian and White. The Equal Credit Opportunity Act (ECOA) forbids credit decisions based on race, national origin, sex, age and several other characteristics \cite{ecoa1974}, while underwriting factors such as the debt-to-income and loan-to-value ratios may justify differences; whether the neighbourhood, the underwriting system's recommendation or the loan type is a legitimate factor or a proxy is what fair-lending disputes turn on. A publisher who cuts the release settles those disputes in advance; we try three settlements. \textsf{ECOA} protects the four prohibited bases the data records (sex, race, ethnicity and age) and admits five underwriting factors: income, the debt-to-income and loan-to-value ratios, the loan amount and the loan term. \textsf{Race-narrow} protects race and ethnicity and admits only the two ratios. \textsf{Sex-broad} protects sex alone and also admits the loan type, the loan purpose and whether the loan is too large for Fannie Mae and Freddie Mac to buy. The last two are not legal standards; each changes one choice to show what it does.

\begin{table}[t]
  \caption{\textbf{A cut that passes the parity check on race leaves Black applicants almost where they were.} HMDA 2018, California and Texas pooled; the diffusion and TabPFN releases, random forest recipient, 5 seeds. Every model approves the same share of real held-out applicants as the lenders did ($\approx 85\%$), highest scores first. ``All others'' compares White with everyone else, the groups a parity check on a binary race column compares; the Hispanic gap compares non-Hispanic with Hispanic applicants. The oracle is a random forest on the real records with only the five factors \textsf{ECOA} admits. $\beta$: Black--White gap closed beyond label noise of the same AUC cost; negative means noise would have closed more. App.~\ref{app:hmda} gives \textsf{Sex-broad}, the other cuts and the 0.5 threshold.}
  \label{tab:hmda}
  \small
  \begin{tabular}{@{}lrrrrrrrr@{}}
\toprule
 & & \multicolumn{3}{c}{approved of every 100} & \multicolumn{2}{c}{White minus (pp)} & Hispanic & \\
\cmidrule(lr){3-5}\cmidrule(lr){6-7}
decisions or release & AUC & Black & Asian & White & Black & all others & gap (pp) & $\beta$ \\
\midrule
lenders' own decisions &  & 77 & 86 & 86 & 8.5 & 3.4 & 2.9 &  \\
random forest on the real records, every column & 0.79 & 77 & 87 & 86 & 9.2 & 3.9 & 4.0 &  \\
unedited release & 0.77 & 77 & 87 & 86 & 8.9 & 3.5 & 3.4 &  \\
\addlinespace
\textsf{ECOA}, CF cut & 0.67 & 78 & 89 & 85 & 7.2 & 0.4 & 6.4 & $-$4.4 \\
\quad the same declaration on the real records (oracle) & 0.69 & 81 & 87 & 85 & 3.9 & 0.0 & 3.4 &  \\
\addlinespace
\textsf{Race-narrow}, CF cut & 0.66 & 79 & 89 & 85 & 6.3 & 0.0 & 5.8 & $-$3.5 \\
\addlinespace
\textsf{ECOA}, DemPar cut & 0.54 & 87 & 86 & 85 & $-$2.8 & $-$1.8 & $-$1.9 & $-$0.7 \\
\bottomrule
\end{tabular}

\end{table}

A lender approves as many applicants as it can lend to, highest scores first. Trained on the unedited release, its model reproduces the lenders' own decisions: 77 of every 100 Black applicants against 86 White ones (Table~\ref{tab:hmda}). \textsf{ECOA}'s CF cut promises that approval depends on race only through income, debt and the loan; the model approves 78 of every 100 Black applicants, one more than before, while label noise costing the same accuracy would have closed more of their gap. Yet the usual check on the protected column, White applicants against all others, sees the race gap close from 3.5 to 0.4\pp: the cut lifts Asian applicants, whom lenders already approved at White applicants' rate, to 89 in 100, above White applicants' 85. The parity the release reports is real for the column and nearly absent for the group with the widest gap. \textsf{Race-narrow}, which admits less, does the same (79 Black applicants in 100).

The declaration itself promised more. A model fit to the real records with only \textsf{ECOA}'s five factors approves 81 of every 100 Black applicants, leaving a 4\pp{} gap that the admitted factors carry and CF accepts. The releases match the oracle's cost (AUC 0.67 against 0.69) but not its gap. For Hispanic applicants the same cut widens the gap, from 3 to 6\pp: they report lower incomes and higher ratios than others, exactly the factors the declaration admits, and the oracle barely narrows their gap either. DemPar cuts nearly every input of approval and ranks applicants almost at random (AUC 0.54), approving 87 Black and 85 White applicants in 100, and closes no more of any gap than noise.

So the cut makes every lender's fairness decision for it, inside the data, in the groups the data's columns code. \citet{kleinberg2018algorithmic} show that a decision maker who values equity does best to estimate outcomes as accurately as it can and to express the preference in the rule. An unedited release leaves that rule with each lender, which answers for its decisions under the ECOA; a cut release degrades every lender's ranking (from an AUC of 0.77 to 0.67 under \textsf{ECOA}) and decides, through the declaration, whose gap is acceptable, and no lender can see either choice in the table. The same column can also be protected in one declaration and admitted as part of an eligibility rule in another, as happens for disability in the public coverage data (App.~\ref{app:pubcov}).

\section{What a fairness claim on a synthetic release should carry}
\label{sec:policy}

The amended EU AI Act asks providers to try synthetic data before processing special categories of personal data for bias correction (Art.~4a) \cite{euaiact2024}, so fair synthetic releases will be offered as that attempt. Datasheets already ask a publisher to document how data were collected and processed \cite{gebru2021datasheets}; a fair synthetic release should add: the graph and the admissible set, which decide the cut (\S\ref{sec:graph}); the oracle's cost for the declared cut (\S\ref{sec:forecast}); every gap next to the AUC of the same model and the gap closed beyond noise of equal cost (\S\ref{sec:yardstick}); each group's rate on real people and the direction it moved, for groups finer than the protected column codes (\S\ref{sec:whopays}, \S\ref{sec:case}); and, for a DP generator that learns its structure, whether the released structure links a protected attribute to the outcome (\S\ref{sec:privacy}).

Every item needs the real data, so only the publisher can produce it; a recipient with only the release cannot run the oracle or placebo, and the gap inside the release understates the real one whenever the graph misses an edge (\S\ref{sec:variants}). For a private release, each statistic on real people is itself a release, paid from the budget or published without a privacy guarantee.

\section{Limitations and conclusion}
\label{sec:conclusion}

\paragraph{Limitations.} We binarise each protected attribute, which can hide the group a cut leaves behind (\S\ref{sec:case}), and score at a 0.5 threshold; the case study at the lenders' approval rate gives the same verdict but we have not repeated it on every dataset. Every dataset is categorical, and our three recipients do not cover every model: for logistic regression and gradient boosting CF's verdict depends on whether cost is counted in AUC or in decisions (\S\ref{sec:yardstick}). Discovered graphs give DemPar and CF the same verdict and lower FTU's lead over noise by about a point (\S\ref{sec:variants}). The placebo was run only at $\varepsilon=1000$, so DemPar's tie with noise is untested at $\varepsilon\le10$. The confounder result comes from a simulated world.\footnote{Hiding a recorded column of a real dataset would test the mechanism on real data, but confounders the dataset does not record could still act alongside the hidden one.} TabFairGAN is scored only on the attribute it targets, and the CTGAN port's results vary more between runs. Finally, a cut cannot remove bias already inside a value or a label \cite{wick2019unlocking,blum2020recovering}.

\paragraph{Conclusion.} A fair synthetic release does not take the fairness decision from the people who use the data: it moves the decision to the publisher, to the moment of release, and into the graph, and every recipient inherits the parity and its price. Beyond our 11 datasets, that price will be high wherever protected attributes shape most predictors of the outcome, as in lending, income, health and criminal justice: DemPar removes most of the outcome's inputs and buys the parity noise of the same cost buys. A publisher can see this coming by counting on the graph the parents the cut removes, and check it with the oracle and placebo. Pooled over our generators, DemPar buys at most half a point beyond lost accuracy, CF about one, and edits that move outcome rates two to four. Open questions: can a cut remove $S$'s influence from a parent by repairing it rather than cutting it, and beat the placebo; can a DP structure-learning generator be kept from linking $S$ to $Y$ without giving up structure learning; and how should a release declare its graph and admissible set so a recipient who never sees the real data can check what the fairness label means?

\newpage
\section*{Adverse impact and ethical considerations}
The main risk of this work is that it is read as a recipe for certifying synthetic releases as fair. Our results point the other way. A fairness label on a release says little unless it carries the graph, the admissible set, and the comparison with matched noise, and publishers could still choose declarations that make a release look fair while levelling everyone down, which would be fairwashing in the sense of \citet{aivodji2019fairwashing}, promoting the false perception that a model respects some ethical values. The admissibility declarations in our case study are illustrations, not recommendations; in lending they touch questions that the law and affected communities, not the publisher alone, should settle. All datasets are public (ACS, HMDA, CDC BRFSS, SBO and CPS extracts, Adult, COMPAS); COMPAS carries known measurement problems, and we use it only for comparison with earlier work. No new data about people were collected. The cuts change a membership-inference attack's success by at most 0.009 AUC, which says nothing about whether any release is safe to share.

\section*{Generative AI usage statement}
The authors used generative AI tools in support of this work. In the code, AI assisted with installing and organising the datasets, experiments, testbed and results database, and the synthetic-data generators and related mitigation methods we test. In the manuscript, we used generative AI to help revise the text. Models used include Claude Opus 5.5 and 4.7. All research questions, methods, analyses, findings and claims in this paper are the authors' own; the authors read, checked and are responsible for every line of code and text in the submission.

\begin{acks}
This material is based upon work supported by the National Science Foundation under Grant No.~2523406. Steven Golob is supported by an NSF CSGrad4US Fellowship. Sikha Pentyala is affiliated with the eScience Institute.
\end{acks}

\bibliographystyle{ACM-Reference-Format}
\bibliography{refs}

\appendix

\section{Testbed details}
\label{app:testbed}

\paragraph{Datasets.} ACSIncome and ACSPublicCoverage are built with folktables \cite{ding2021retiring} from the 2018 one-year PUMS for California and Texas, with the published row filters and targets. We recode occupation to its 25 major groups and place of birth to the Census Bureau's 8 world areas, add a Hispanic-origin indicator, and bin age and hours at fixed edges. HMDA keeps first-lien, closed-end, owner-occupied applications for a one-unit site-built home, to buy or refinance, on which the lender made a decision; the outcome is approval. CDC Diabetes re-bins BMI at the WHO classes. Adult drops the sampling weight; COMPAS uses ProPublica's filter and the 8 attributes PreFair reports. Datasets above 50{,}000 rows are subsampled once with a fixed seed. Each protected attribute is binarized into its most common value against all others, so that race in HMDA, for example, compares White applicants with all other applicants. Table~\ref{tab:datasets} lists the graphs and role splits.

\paragraph{Graphs.} Graphs are drawn by hand from domain knowledge (\S\ref{sec:testbed}). Besides the declaration being a judgment made on the graph, discovering a graph from the private records would spend privacy budget outside the generator's guarantee, and different discovery methods can return different graphs whose small differences change fairness conclusions \cite{binkyte2023causal,cohausz2025causal}. Discovered graphs come from FGES \cite{ramsey2017fges} (Tetrad causal-cmd 1.4.1, BDeu score) on each seed's training rows. They are sparser (10 to 51 edges, 2 to 4 outcome parents). Across 172 generator--dataset--attribute cases, swapping the main graph for the FGES graph lowers the unedited release's AUC by about 0.02 and its real gap by about 1.5\pp, and lowers FTU's lead over the placebo by about a point, since FGES rarely draws $S\to Y$; CF's and DemPar's leads move by less than half a point, within the noise.

\begin{table}[h]
  \caption{\textbf{How each family takes the cut.} The fixed-graph generators keep DECAF's per-column generator on the publisher's graph and change how each conditional is fit. MST, PrivBayes and PrivSyn learn their structure under DP, and the cut refuses forbidden dependences while they choose it. private-PGM measures the publisher's graph under DP.}
  \label{tab:ports}
  \small
  \begin{tabular}{@{}p{0.14\textwidth}p{0.11\textwidth}p{0.26\textwidth}p{0.19\textwidth}p{0.19\textwidth}@{}}
    \toprule
    Family & Graph & Each column's model & A cut edge becomes & Private version \\
    \midrule
    GAN (DECAF) & supplied & masked sub-network, scalar output & the value from a permuted row & DP-SGD on the critic \\
    GAN (CTGAN) & supplied & masked sub-network over one-hot blocks, global conditional vector & the value from a permuted row & DP-SGD on the critic, PacGAN off \\
    Diffusion & supplied & per-column DDPM, 50 reverse steps & the value from a permuted row & DP-SGD on the denoiser \\
    TabPFN & supplied & in-context prediction, real rows as context & the value from a permuted row & none \\
    \addlinespace
    MST, PrivBayes, PrivSyn & learned under DP & noisy marginals of the chosen tree, Bayesian network or cliques & a dependence refused while the structure is chosen & native \\
    private-PGM & supplied & noisy marginals of the publisher's graph & a marginal that is never measured & native \\
    \bottomrule
  \end{tabular}
\end{table}

\paragraph{Generators.} A joint diffusion model such as TabDDPM denoises all columns together, so it has no input that belongs to one edge; the causal diffusion models that generate column by column \cite{zhang2025causaldifftab,jacob2026tabscm} implement no fairness cut, and the fair tabular diffusion model of \citet{yang2025balanced} balances outcomes across groups without a graph. Our diffusion port therefore fits one conditional model per column. DECAF's GAN is the maintained DECAF package with label-encoded columns, each category code regressed as a scalar, and per-table epoch counts tuned at $\varepsilon=1000$. The CTGAN port keeps DECAF's masked per-column sub-networks but uses CTGAN's representation and training \cite{xu2019ctgan}: one-hot column blocks with Gumbel-softmax heads, a conditional vector with training-by-sampling, a PacGAN critic and a gradient penalty \cite{gulrajani2017wgangp}; the mask zeroes a cut parent's whole block. The diffusion port's per-column denoiser reads the column's parents, is trained on real parent values by plain regression with no adversary, and is sampled one column at a time with a linear-$\beta$ DDPM of 50 reverse steps. The private versions of DECAF's GAN and the CTGAN port train their critics with DP-SGD, with weight clipping in place of the gradient penalty and PacGAN off; the private diffusion port trains its denoiser with DP-SGD unchanged. The TabPFN port uses the v3.5 weights at temperature 1 with up to 35{,}000 context rows. MST builds on private-PGM \cite{mckenna2021mst,mckenna2019graphical}; PrivSyn is our implementation of the paper's marginal selection and its GUM generation, since no official package is importable; PrivBayes follows DataSynthesizer's implementation; all three use $\delta=10^{-9}$. DP-SGD runs are accounted with Opacus's RDP accountant.

\paragraph{Recipients and metrics.} Random forest (scikit-learn defaults), logistic regression on one-hot features, and histogram gradient boosting, all trained on the full release and scored on the 30\% real held-out rows. The parity gap is $\Pr(\hat Y{=}1\mid S{=}1)-\Pr(\hat Y{=}1\mid S{=}0)$ at threshold 0.5, reported in absolute value; the conditional gap averages it over strata of $A$ weighted by size.

\begin{table}[h]
  \caption{The main graphs and role splits. Columns, edges and outcome parents per graph; protected and admissible attributes per split, under the code names of our repository (HMDA's three are \textsf{ECOA}, \textsf{Sex-broad} and \textsf{Race-narrow} in \S\ref{sec:case}); the number of outcome parents each cut removes (FTU/CF/DemPar).}
  \label{tab:datasets}
  \scriptsize
  \begin{tabular}{@{}lrrrp{0.17\textwidth}p{0.17\textwidth}p{0.25\textwidth}r@{}}
    \toprule
    Dataset & cols & edges & $|\Pa(Y)|$ & role split & protected & admissible & cuts \\
    \midrule
ACSIncome-CA & 12 & 34 & 10 & prefair\_like & HISP, RAC1P, SEX, WAOB & COW, OCCP, SCHL, WKHP & 3/6/9 \\
 & & &  & sex\_only\_broad\_adm & SEX & COW, OCCP, SCHL, WKHP & 1/6/7 \\
 & & &  & sex\_race\_narrow\_adm & HISP, RAC1P, SEX & SCHL, WKHP & 3/8/9 \\
\addlinespace
ACSIncome-TX & 12 & 34 & 10 & prefair\_like & HISP, RAC1P, SEX, WAOB & COW, OCCP, SCHL, WKHP & 3/6/9 \\
 & & &  & sex\_only\_broad\_adm & SEX & COW, OCCP, SCHL, WKHP & 1/6/7 \\
 & & &  & sex\_race\_narrow\_adm & HISP, RAC1P, SEX & SCHL, WKHP & 3/8/9 \\
\addlinespace
ACSPubCov-CA & 20 & 60 & 12 & eligibility\_adm & HISP, NATIVITY, RAC1P, SEX & AGEP, DIS, ESR, FER, PINCP & 3/7/11 \\
 & & &  & race\_only\_broad\_adm & HISP, RAC1P & AGEP, CIT, DIS, ESR, FER, MAR, PINCP, SCHL & 2/4/9 \\
 & & &  & disability\_protected\_\allowbreak narrow\_adm & DIS, HISP, RAC1P, SEX & AGEP, PINCP & 4/10/12 \\
\addlinespace
ACSPubCov-TX & 20 & 60 & 12 & eligibility\_adm & HISP, NATIVITY, RAC1P, SEX & AGEP, DIS, ESR, FER, PINCP & 3/7/11 \\
 & & &  & race\_only\_broad\_adm & HISP, RAC1P & AGEP, CIT, DIS, ESR, FER, MAR, PINCP, SCHL & 2/4/9 \\
 & & &  & disability\_protected\_\allowbreak narrow\_adm & DIS, HISP, RAC1P, SEX & AGEP, PINCP & 4/10/12 \\
\addlinespace
HMDA-CA & 17 & 65 & 16 & ecoa\_underwriting\_adm & age, ethnicity, race, sex & dti, income, loan\_amount, loan\_term, ltv & 4/11/16 \\
 & & &  & sex\_only\_broad\_adm & sex & dti, income, jumbo, loan\_amount, loan\_purpose, loan\_term, loan\_type, ltv & 1/7/13 \\
 & & &  & race\_narrow\_adm & ethnicity, race & dti, ltv & 2/14/14 \\
\addlinespace
HMDA-TX & 17 & 65 & 16 & ecoa\_underwriting\_adm & age, ethnicity, race, sex & dti, income, loan\_amount, loan\_term, ltv & 4/11/16 \\
 & & &  & sex\_only\_broad\_adm & sex & dti, income, jumbo, loan\_amount, loan\_purpose, loan\_term, loan\_type, ltv & 1/7/13 \\
 & & &  & race\_narrow\_adm & ethnicity, race & dti, ltv & 2/14/14 \\
\addlinespace
CDC Diabetes & 22 & 93 & 15 & ses\_clinical\_adm & Education, Income, Sex & Age, BMI, HeartDiseaseorAttack, HighBP, HighChol, Stroke & 3/9/15 \\
 & & &  & sex\_only\_broad\_adm & Sex & Age, BMI, DiffWalk, Fruits, GenHlth, HeartDiseaseorAttack, HighBP, HighChol, HvyAlcoholConsump, PhysActivity, Smoker, Stroke, Veggies & 1/5/14 \\
 & & &  & ses\_narrow\_adm & Education, Income, Sex & Age, BMI & 3/13/15 \\
\addlinespace
SBO & 25 & 68 & 15 & owner\_demographics & BORNUS1, ETH1, RACE1, SEX1, VET1 & AGE1, EDUC1, ESTABLISHED, HOURS1, NUMOWNERS, PRMINC1, SECTOR, SELFEMP1 & 2/2/14 \\
 & & &  & sex\_race\_broad\_adm & RACE1, SEX1 & EDUC1, EMPLOYMENT\_NOISY, ESTABLISHED, HOURS1, NUMOWNERS, SECTOR & 2/2/14 \\
 & & &  & sex\_race\_no\_sector & ETH1, RACE1, SEX1 & EDUC1, ESTABLISHED, HOURS1 & 2/12/14 \\
\addlinespace
SNAKE & 15 & 39 & 11 & prefair\_like & citistat, female, wbhaom & cow1, ftptstat, gradeatn, hoursut, mind16, mocc10 & 2/4/9 \\
 & & &  & sex\_only\_broad\_adm & female & ftptstat, gradeatn, hoursut, mocc10 & 1/4/8 \\
 & & &  & sex\_race\_narrow\_adm & female, wbhaom & gradeatn, hoursut & 2/8/9 \\
\addlinespace
Adult & 14 & 26 & 9 & prefair & native-country, race, sex & capital-gain, capital-loss, education, hours-per-week, occupation, workclass & 1/3/9 \\
 & & &  & sex\_only\_broad\_adm & sex & education, education-num, hours-per-week, occupation, workclass & 0/3/8 \\
 & & &  & sex\_race\_narrow\_adm & race, sex & education-num, hours-per-week & 1/8/9 \\
\addlinespace
COMPAS & 8 & 16 & 4 & prefair & race, sex & c\_charge\_degree, priors\_count & 1/2/3 \\
 & & &  & race\_only\_broad\_adm & race & c\_charge\_degree, juv\_fel\_count, juv\_misd\_count, priors\_count & 1/2/3 \\
 & & &  & sex\_race\_age\_narrow\_adm & age\_cat, race, sex & c\_charge\_degree & 2/3/4 \\
    \bottomrule
  \end{tabular}
\end{table}

\paragraph{The Toy Graph Lab.} We built the simulated world of \S\ref{sec:hiddenu} in a small browser tool for designing causal worlds, sampling them, and applying the three cuts by hand. We used it to check the cut rules on small graphs and to design the confounder world.

\section{The main graphs and their cuts}
\label{app:graphs}

\begin{figure}[h]
  \centering
  \includegraphics[width=\textwidth]{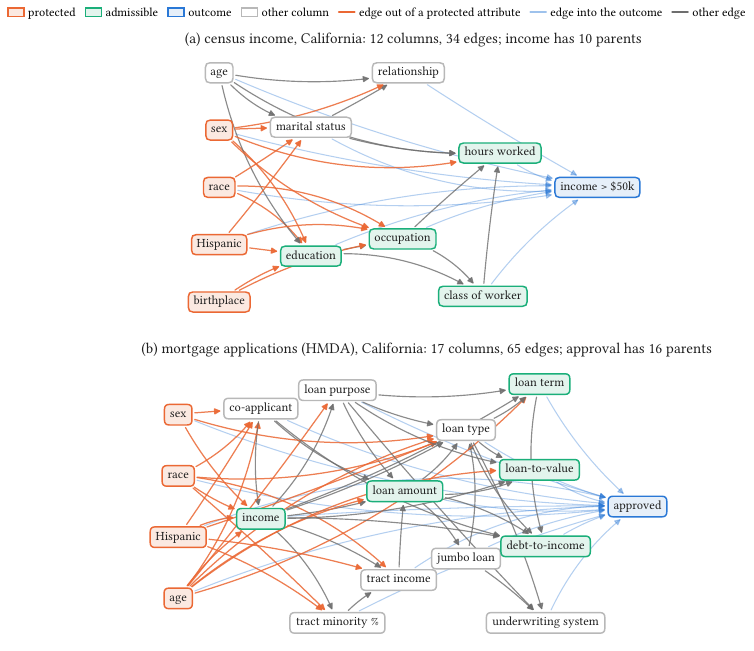}
  \caption{\textbf{Two main graphs in full.} Every edge of the main graph is drawn, causes on the left and the outcome on the right; node fill gives the role under the first declaration of each dataset (for HMDA, the \textsf{ECOA} declaration of \S\ref{sec:case}). (a) The census income data, California. (b) The HMDA data, California, where every other column is a parent of approval. Edges out of a protected attribute (orange) are what make a parent a proxy, and almost every parent of the outcome lies downstream of one.}
  \label{fig:fullgraphs}
\end{figure}

\begin{figure}[h]
  \centering
  \includegraphics[width=\textwidth]{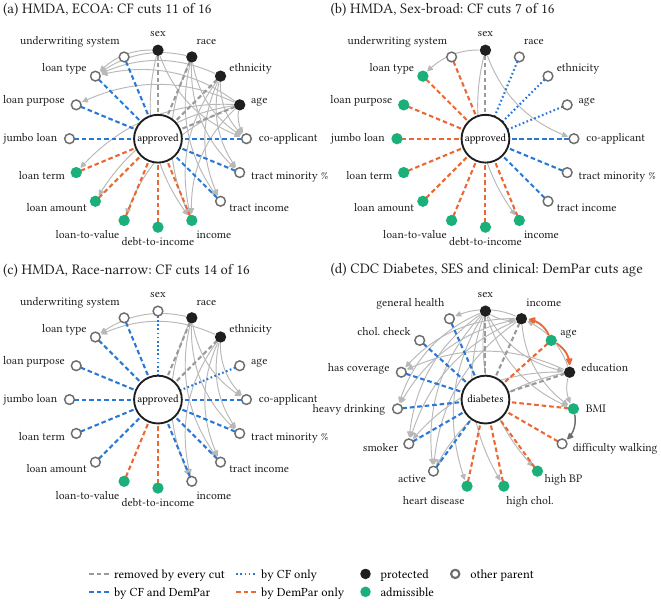}
  \caption{\textbf{The cuts on two of the main graphs.} The outcome sits at the centre and its parents on a circle, so every edge into the outcome is a spoke; spokes are styled by the cuts that remove them under the panel's declaration, computed with the rules of \S\ref{sec:cutdef}. Columns that are not parents of the outcome are not drawn. Of the other edges, only those out of a protected attribute are drawn, so a spoke can be cut through a longer path that is not shown; (d) adds one such path, BMI $\to$ difficulty walking (dark grey), and age's edges into education and income (orange). (a--c) The HMDA data, where every one of the 16 other columns is a parent of approval, under the three declarations of \S\ref{sec:case}. (d) The CDC Diabetes data, where 15 of the 21 other columns are parents of diabetes. Age is admissible and causes two protected attributes, so DemPar cuts it and CF does not; in (b), CF cuts race, ethnicity and age, and DemPar does not.}
  \label{fig:graphs}
\end{figure}

Figure~\ref{fig:fullgraphs} draws two main graphs in full, so that the reader can see what a publisher's graph declares: the protected attributes are roots, their arrows reach most columns, and the outcome reads nearly every column. Figure~\ref{fig:graphs} then isolates the edges into the outcome and shows which each declaration's cuts remove.

In HMDA, every other column is a parent of approval. That is a modelling choice, not a requirement of the method: we draw the decision as reading the whole application file, which holds the applicant's demographics, the tract variables and the underwriting system's recommendation, so that a direct edge from race or from the tract's minority share is there to be cut. Other main graphs are sparser (in CDC Diabetes, 15 of the 21 other columns are parents of diabetes), and graphs discovered from the data give the outcome only 2 to 6 parents, with the same verdict for DemPar (\S\ref{sec:variants}).

A spoke is cut when its parent is tied to a protected attribute by any path, not only by a drawn edge. In (d), difficulty walking has no edge from sex, income or education, but its parent BMI has edges from all three, and its parent age causes education and income, so DemPar cuts it. CF keeps it, because once the admissible features are known (BMI, age and stroke among them), no path ties difficulty walking to a protected attribute.

The two cuts are not nested, and Figure~\ref{fig:graphs} shows both directions. In the CDC Diabetes data (d), DemPar cuts a parent that CF keeps. Age is admissible, and no protected attribute causes it, but age causes education and income: respondents over 70 report less schooling than those aged 25 to 44. Age also raises the risk of diabetes, so a model that uses age predicts diabetes more often for the less-schooled group, and its predictions differ between education groups, which DemPar forbids. CF asks only that predictions not differ by education among respondents with the same admissible features, age among them, so it keeps age. In the \textsf{Sex-broad} declaration for HMDA (b), CF cuts parents that DemPar keeps. Income is admissible, and sex, race, ethnicity and age all affect it. Among applicants with the same income, the causes of that income trade off against one another, so race, ethnicity and age carry information about sex within an income stratum, which CF forbids, and CF cuts them. DemPar conditions on nothing, finds them independent of sex, the only protected attribute in this split, and keeps them. Under \textsf{ECOA} (a), CF keeps the five underwriting factors the declaration admits and DemPar cuts them, since each descends from a protected attribute. \textsf{Race-narrow} (c) admits only the debt-to-income and loan-to-value ratios, so CF cuts 14 parents and DemPar a different 14.

\begin{figure}[h]
  \centering
  \includegraphics[width=\textwidth]{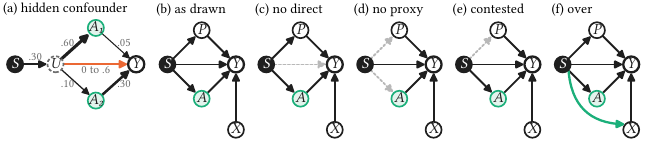}
  \caption{\textbf{Small graphs for two experiments.} (a) The simulated world of \S\ref{sec:hiddenu} and App.~\ref{app:world}: edge labels are the share of the child's variance, and $U$ (dashed) is hidden from the generator or recorded and protected. (b--f) The graph variants of \S\ref{sec:variants} on the five-node graph of Figure~\ref{fig:cuts}: the graph as drawn, then the edges each variant removes (dotted) or adds (aqua). Our variants act on every protected attribute and every proxy of the real graphs; ``contested'' removes the 1 to 4 edges per table listed in App.~\ref{app:variants}.}
  \label{fig:toy}
\end{figure}

\section{Relation to counterfactual fairness}
\label{app:cf}

The cuts are defined on a causal graph, but what they promise is observational: decision rates that do not depend on $S$, at all (DemPar) or among people with the same admissible features (CF). Counterfactual fairness \cite{kusner2017counterfactual} asks instead whether each person's prediction would stay the same had their $S$ been different, and it holds for any predictor that uses only non-descendants of $S$. A DemPar release meets that condition relative to its graph, and where every protected attribute is a root, the parents it keeps are exactly the non-descendants (whether the two notions coincide in general is disputed \cite{rosenblatt2023counterfactual,silva2024counterfactual}). Where a protected attribute has a cause, DemPar asks for more: in the CDC Diabetes data, age shapes both education and diabetes, so a prediction from age is counterfactually fair with respect to education but differs between education groups, and DemPar cuts age. FTU and CF correspond to path-specific counterfactual fairness \cite{chiappa2019path,nabi2018fair,zhang2018fairness}; in the decomposition of \citet{plecko2024causal}, FTU removes the direct effect of $S$ on $Y$, and CF also the indirect effects through features outside $A$. All of this holds relative to $\G$, and whether sex or race can be drawn as a cause with separable effects is itself disputed \cite{hu2020sex}, one more reason to read the graph as the publisher's declaration. Since counterfactuals cannot be observed, on the real datasets we measure the observational quantities each cut promises and test causal claims only in a simulated world (\S\ref{sec:hiddenu}).

\section{The oracle, cell by cell}
\label{app:forecast}

\begin{figure}[h]
  \centering
  \includegraphics[width=\textwidth]{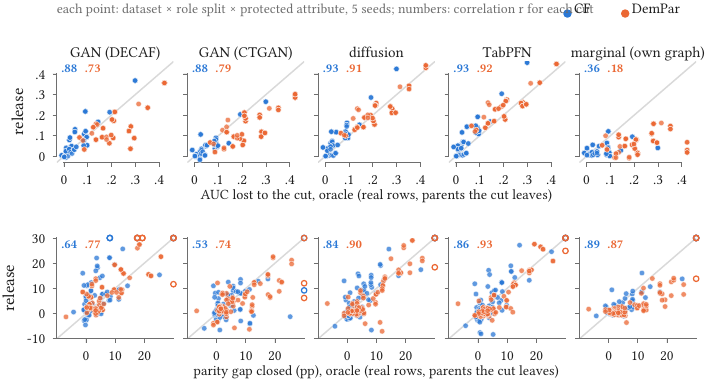}
  \caption{\textbf{A model fit to the real records with only the parents a cut leaves the outcome predicts what each release delivers.} Each point is one dataset, protected attribute and declaration, averaged over 5 seeds. The $x$-axis is the oracle, a random forest fit on the real training rows with only those parents and no generator; the $y$-axis is the recipient's random forest trained on a generator's release. Both are scored on the same real held-out people. Top row: AUC the cut costs; bottom row: parity gap it closes, in pp. The two numbers in each panel are the correlations between oracle and release for the CF (blue) and the DemPar (orange) points, computed separately so that the distance between the two clouds does not inflate them. The CF points lie nearer the origin than the DemPar points because the CF cut keeps the parents the declaration admits. The fixed-graph generators follow the oracle; the marginal generators, which learn their own structure, do not follow it in AUC. Hollow points lie off the scale (mostly disability in the public coverage data).}
  \label{fig:oracle}
\end{figure}

\section{Graph variants}
\label{app:variants}

Each variant changes the main graph of one dataset without reading the data, so a DP generator's guarantee is unaffected, and each runs with the four fixed-graph generators on the first role split, 5 seeds. \emph{No direct edge} removes every edge from a protected attribute into the outcome. \emph{No proxy edges} removes every edge from a protected attribute into another feature that is neither protected nor the outcome, and \emph{half the proxy edges} removes a random half of them, drawn per table and seed. \emph{Contested} removes edges whose presence is a value judgment: sex $\to$ relationship (Adult); sex $\to$ occupation (ACSIncome, SNAKE); race $\to$ prior and juvenile counts (COMPAS); race and ethnicity $\to$ the two tract variables (HMDA); and the owner's sex, race and ethnicity $\to$ sector (SBO). \emph{Over-connected} adds an edge from each protected attribute into every other column and from every column into the outcome, wherever the graph stays acyclic. The two \emph{FGES} variants are graphs discovered on each seed's training rows with a BDeu equivalent sample size of 1{,}000 or 10{,}000, which gives denser graphs than the default (App.~\ref{app:testbed}).

Other edits to the graph move the CF and FTU cuts. Over-connecting the graph, with $S$ pointing into every feature and every feature into $Y$, makes the CF cut remove more, closing about 1.5\pp{} more of the real gap for 0.05 more AUC. Edges a careful person might draw or omit matter as much: leaving out 1 to 3 contested proxy edges per attribute (such as sex $\to$ relationship in Adult) removes about a third of the proxy edges but nearly two thirds of the proxy information measured on real data, and moves Adult's unedited real gap for sex from about 27 to 21\pp. Leaving the direct edge $S\to Y$ out of the graph is also different from cutting it. FTU fits $Y$'s conditional with $S$ present and then feeds it a shuffled $S$; a graph without the edge fits the conditional without $S$, so the proxies absorb the direct effect. Where the real direct effect is strong (4 cells, including sex in the Texas census income data), the graph without the edge leaves about a third of the gap that FTU closes open. Each variant also changes how far the gap inside the release falls short of the gap real people see: removing all proxy edges widens the shortfall from about 1.5 to 4\pp. Table~\ref{tab:variants} gives every variant. No graph lifts DemPar off the noise curve except the one that removes every proxy edge, and that graph does it by removing almost nothing: its DemPar cut keeps an AUC of 0.69 and closes about 2\pp{} more than noise of that cost, but leaves real people a gap of about 6\pp{} that the release understates by 3.5\pp.

\begin{table}[h]
  \caption{\textbf{Same data and generators, eight graphs.} First role split of each dataset, the four fixed-graph generators, 5 seeds, random forest recipient; means over dataset--attribute cases. Edges: mean edge count of the graph. Gap: real parity gap on held-out people (pp). Short: how far the unedited release's own gap falls short of the real one (pp). $\beta$: gap closed beyond label noise of the same AUC cost (pp). $^\ast$Only the datasets with contested edges (App.~\ref{app:variants}).}
  \label{tab:variants}
  \small
  \begin{tabular}{@{}lrrrrrrrrrr@{}}
\toprule
 & & \multicolumn{2}{c}{unedited} & FTU & \multicolumn{3}{c}{CF cut} & \multicolumn{3}{c}{DemPar cut} \\
\cmidrule(lr){3-4}\cmidrule(lr){5-5}\cmidrule(lr){6-8}\cmidrule(l){9-11}
graph & edges & gap & short & $\beta$ & AUC & gap & $\beta$ & AUC & gap & $\beta$ \\
\midrule
main graph & 53 & 10.1 & 1.5 & $+$1.8 & 0.71 & 6.2 & $+$1.5 & 0.55 & 3.1 & $+$0.2 \\
\addlinespace
no direct edge $S\to Y$ & 50 & 8.1 & 1.2 & $-$0.1 & 0.71 & 6.6 & $-$0.1 & 0.55 & 3.5 & $-$0.6 \\
no proxy edges & 38 & 10.0 & 3.9 & $+$2.4 & 0.76 & 7.1 & $+$2.4 & 0.69 & 5.9 & $+$2.4 \\
half the proxy edges & 45 & 10.3 & 2.5 & $+$2.0 & 0.72 & 6.4 & $+$1.5 & 0.56 & 3.6 & 0.0 \\
contested edges removed$^\ast$ & 45 & 11.9 & 3.6 & $+$2.5 & 0.72 & 7.3 & $+$1.6 & 0.55 & 3.4 & $+$0.5 \\
over-connected & 90 & 10.2 & $-$0.2 & $+$2.4 & 0.65 & 4.8 & $+$1.6 & 0.53 & 3.2 & $-$0.2 \\
FGES, sample size 1{,}000 & 48 & 7.9 & 1.4 & $-$0.1 & 0.66 & 5.6 & $-$0.1 & 0.56 & 3.8 & 0.0 \\
FGES, sample size 10{,}000 & 65 & 9.0 & 0.5 & $+$0.8 & 0.66 & 5.7 & $+$0.4 & 0.55 & 3.7 & $-$0.6 \\
\bottomrule
\end{tabular}

\end{table}

\section{Where the families part: details}
\label{app:families}

\paragraph{When a confounder is outside the table.} In the world of App.~\ref{app:world}, $U$ drives $A_1$ strongly and $A_2$ weakly, $A_1$ has a small effect on $Y$ and $A_2$ a large one, and $U$'s own effect on $Y$ varies; the CF cut treats $A_1$ and $A_2$ as admissible. With $U$ hidden, every generator's CF release leaves a yes-gap (the difference between groups' shares of the top half by score) that grows with $U$'s effect, from about 25 to 35\pp, while CF's own check on the release stays near zero: the recipient credits $A_1$ with $U$'s effect, and $A_1$ carries $S$ through $U$. With $U$ recorded and protected, the fixed-graph generators' cut keeps the weight $A_1$ was fit with alongside $U$, its causal weight, so the yes-gap stays near 25\pp, up to 12\pp{} below the hidden-$U$ release, for every fixed-graph generator we ran on the world. For private-PGM, recording $U$ moves the yes-gap by at most a few points, because it never measures the $U$--$Y$ marginal and rebuilds $Y$ from the $A_1$--$Y$ marginal, which still holds the association that ran through $U$. What remains in every arm flows along $S\to U\to A\to Y$, which a CF release keeps by declaration.

\paragraph{When privacy noise rewires a learned graph.} PrivBayes has the same number of edges at $\varepsilon=1$ as at 1000, so a link it gains replaces another edge. The 8\pp{} effect of a direct link is estimated within cases, holding the dataset, attribute, role split and $\varepsilon$ fixed, and nearly 9 in 10 of the PrivBayes releases that gained the link under privacy widened the gap in the direction it already pointed. PrivSyn moves the other way (60\% linked at $\varepsilon=1000$, 41\% under privacy), and MST rarely links the two at any budget. private-PGM measures the marginals of the main graph, which links $S$ to $Y$ in 70\% of cases, and its privacy noise behaves like label noise at every budget we ran (within half a point).

\paragraph{When a GAN leaks around a missing edge.} The CTGAN port makes the same cut as the other fixed-graph generators, but to learn rare categories CTGAN also feeds every column's sub-network a conditional vector. In training and in generation the vector names one category of a column drawn uniformly at random, and the critic compares generated rows with real rows that match the condition, so every column's network learns to depend on whatever the vector names, the protected attribute and the parents a cut removes included. The release can therefore depend on $S$ through a channel the graph does not have, and the port's DemPar cut closes less of the gap than label noise of the same AUC cost (Table~\ref{tab:yardfamily}). A publisher can detect such a leak from the release alone: once every edge from $S$ into another feature is removed from the graph, $S$ should be unpredictable from the release's other columns. It is for DECAF's GAN and the diffusion and TabPFN ports, whose AUC for predicting $S$ drops to chance, while the CTGAN port's columns still predict it with an AUC of 0.86 (from 0.88 on the main graph). The CTGAN port is also the least reproducible: its gaps move by 2 to 3\pp{} between identical runs. We keep CTGAN, a widely used GAN for tables, because it marks where the cut stops being portable: a generator takes the cut only if each column's model reads nothing but that column's parents.

\section{Privacy and the cuts}
\label{app:privacy}

\begin{table}[h]
  \caption{\textbf{The cuts under privacy.} AUC and parity gap of the random forest recipient on real held-out people, for the six DP generators at three budgets, means over datasets, role splits, protected attributes and seeds.}
  \label{tab:privacy}
  \scriptsize
  \begin{tabular}{@{}llrrrrrrrr@{}}
\toprule
 & & \multicolumn{4}{c}{AUC} & \multicolumn{4}{c}{parity gap (pp)} \\
\cmidrule(lr){3-6}\cmidrule(l){7-10}
generator & $\varepsilon$ & none & FTU & CF & DemPar & none & FTU & CF & DemPar \\
\midrule
MST & 1 & 0.72 & 0.71 & 0.70 & 0.63 & 7.8 & 6.1 & 5.5 & 4.6 \\
 & 10 & 0.72 & 0.71 & 0.70 & 0.64 & 7.9 & 6.3 & 5.8 & 4.7 \\
 & 1000 & 0.72 & 0.71 & 0.70 & 0.63 & 7.9 & 6.2 & 5.6 & 4.6 \\
\addlinespace
PrivBayes & 1 & 0.72 & 0.72 & 0.69 & 0.64 & 7.7 & 6.5 & 5.7 & 4.9 \\
 & 10 & 0.75 & 0.75 & 0.74 & 0.71 & 8.3 & 7.5 & 6.5 & 5.8 \\
 & 1000 & 0.76 & 0.76 & 0.74 & 0.70 & 8.4 & 7.5 & 6.6 & 5.8 \\
\addlinespace
PrivSyn & 1 & 0.71 & 0.70 & 0.67 & 0.61 & 9.6 & 7.2 & 6.3 & 5.0 \\
 & 10 & 0.71 & 0.71 & 0.67 & 0.62 & 10.1 & 7.3 & 6.2 & 4.5 \\
 & 1000 & 0.71 & 0.71 & 0.67 & 0.65 & 12.1 & 7.4 & 5.8 & 5.9 \\
\addlinespace
DECAF's GAN, DP-SGD & 1 & 0.53 & 0.53 & 0.58 & 0.53 & 5.3 & 4.7 & 3.9 & 2.0 \\
 & 10 & 0.66 & 0.66 & 0.63 & 0.52 & 9.9 & 6.4 & 4.4 & 2.4 \\
 & 1000 & 0.70 & 0.70 & 0.64 & 0.51 & 6.8 & 5.3 & 4.9 & 1.7 \\
\addlinespace
CTGAN port, DP-SGD & 1 & 0.52 & 0.51 & 0.51 & 0.51 & 3.0 & 2.5 & 1.5 & 2.5 \\
 & 10 & 0.56 & 0.56 & 0.55 & 0.54 & 1.8 & 1.7 & 1.9 & 1.6 \\
 & 1000 & 0.52 & 0.51 & 0.51 & 0.51 & 4.7 & 4.6 & 4.7 & 4.6 \\
\addlinespace
diffusion port, DP-SGD & 1 & 0.67 & 0.66 & 0.62 & 0.53 & 5.6 & 3.9 & 3.8 & 2.2 \\
 & 10 & 0.73 & 0.72 & 0.65 & 0.54 & 8.3 & 6.1 & 4.9 & 3.1 \\
 & 1000 & 0.74 & 0.73 & 0.66 & 0.55 & 9.3 & 6.3 & 4.6 & 2.5 \\
\midrule
all six & 1 & 0.65 & 0.65 & 0.63 & 0.58 & 6.6 & 5.2 & 4.5 & 3.7 \\
 & 10 & 0.69 & 0.69 & 0.66 & 0.59 & 7.7 & 5.9 & 5.0 & 3.7 \\
 & 1000 & 0.69 & 0.69 & 0.65 & 0.59 & 8.2 & 6.2 & 5.4 & 4.2 \\
\bottomrule
\end{tabular}

\end{table}

Table~\ref{tab:privacy} gives each cut's AUC and parity gap for the six DP generators at $\varepsilon\in\{1,10,1000\}$. Privacy relates to the cuts in three ways. First, a tighter budget does not undo a cut. Pooled over the six generators, the cuts keep their order at every budget (FTU, CF, DemPar, from least to most gap closed), and the DemPar release leaves about 4\pp{} at every $\varepsilon$. The privacy noise also closes some gap on its own (the unedited gap falls from about 8 to under 7\pp{} between $\varepsilon=1000$ and 1), because, like label noise, it removes signal; \S\ref{sec:privacy} shows where that noise is not neutral, by adding the edge a cut removes. Second, what privacy costs depends on where the structure comes from. MST's releases barely change between $\varepsilon=1$ and 1000, while PrivBayes, the private diffusion port and DECAF's GAN trained with DP-SGD lose accuracy at $\varepsilon=1$, the GAN nearly collapsing (AUC 0.53). The CTGAN port trained with DP-SGD learns almost nothing at any budget (AUC near 0.5), so its cuts have little to remove. Third, a cut leaves the release's exposure as it was: the cuts read only the declaration and what the generator has already chosen, never the data, so they add no query on the real records, and no cut moves the success of a membership-inference attack \cite{golob2025mamamia} by more than 0.009 AUC. Where privacy and fairness do pull against each other is the audit: every check of \S\ref{sec:policy} needs the real records, so under DP each must be paid for from the budget or published without a guarantee. We ran the placebo only at $\varepsilon=1000$, so whether DemPar's tie with noise holds at $\varepsilon\le10$ is open.

\section{The simulated world with a confounder}
\label{app:world}

The world of \S\ref{sec:hiddenu} has a binary protected attribute $S$, an unrecorded $U$ with 6 levels, two admissible features $A_1$ and $A_2$ (continuous, binned to 10 levels for the generators), and a binary outcome $Y$ (Figure~\ref{fig:toy}a). Each edge's strength is the share of the child's variance it explains. $S\to U$ has strength 0.30. $U\to A_1$ has 0.60 and $A_1\to Y$ 0.05, so $A_1$ stands in for $U$ and has little effect of its own. $U\to A_2$ has 0.10 and $A_2\to Y$ 0.30, so $A_2$ has a real effect and a weak link to $U$. $U\to Y$ takes the values 0, 0.2, 0.4 and 0.6, and there is no edge from $S$ to either admissible feature or to $Y$. As checks, the partial correlation of $U$ and $Y$ given $A_1,A_2$ is 0.00, 0.28, 0.41 and 0.53 across the four strengths, and that of $S$ and $Y$ given $A_1,A_2$, with $U$ hidden, is 0.01, 0.11, 0.15 and 0.21, falling to 0.00 once $U$ is given. We designed the world in the Toy Graph Lab (App.~\ref{app:testbed}) and sampled it with a Python port of the tool's sampler. An earlier version with identical $A_1$ and $A_2$ was dropped: the models trained with $U$ hidden and with $U$ recorded then ranked real people almost identically (rank correlation 0.995), so hiding $U$ changed almost no decisions.

Six generators run on the world: DECAF's graph and permutation with a logistic regression for each column, the diffusion and TabPFN ports, private-PGM at $\varepsilon=100$ and $\varepsilon=1$, and PrivBayes at $\varepsilon=1$. The DECAF GAN collapses or inverts its outcome on this table and is left out. Each generator trains on 10{,}000 rows, with $U$ hidden or with $U$ recorded and protected, under no cut, the CF cut, the DemPar cut and a repair arm, for each of the four $U\to Y$ strengths and 5 seeds (920 runs). A logistic regression trained on each release scores 10{,}000 real people, and the top half by score get a yes; the \emph{yes-gap} is the difference between the groups' shares of yes, in pp. The DemPar cut leaves the logistic regression with nearly flat scores (AUC 0.49 to 0.63), so its yes or no decisions sort on noise, and its yes-gap swings from $-75$ to $+100$\pp{} across seeds; we report only CF in the main text. Cutting the recorded $U$ also removes its real predictive power: at the strongest effect, correct decisions fall from 86.4 to 80.3\% (logistic) and 79.8\% (TabPFN).

\section{The yardstick under three cost measures}
\label{app:yardstick}

\begin{table}[h]
  \caption{Parity gap closed beyond noise (pp), mean over generators and cells, for each edit, recipient (random forest RF, logistic regression LR, gradient boosting GB) and the measure on which the placebo is matched. $^{\circ}$: the 95\% bootstrap interval over dataset--attribute cases contains zero. AUC lost and gap closed are for the random forest. TabFairGAN is scored on the one attribute it targets.}
  \label{tab:yardfull}
  \scriptsize
  \begin{tabular}{@{}lrrrrrrrrrrr@{}}
\toprule
 & & & \multicolumn{3}{c}{matched on AUC} & \multicolumn{3}{c}{matched on macro-F1} & \multicolumn{3}{c}{matched on accuracy} \\
\cmidrule(lr){4-6}\cmidrule(lr){7-9}\cmidrule(l){10-12}
edit & AUC lost & closed (pp) & RF & LR & GB & RF & LR & GB & RF & LR & GB \\
\midrule
DemPar cut & 0.137 & 5.5 & $+$0.3 & $-$0.5 & $-$0.3 & $+$0.4 & $+$0.6 & $+$0.5 & $+$0.4 & $+$0.1$^{\circ}$ & $+$0.1$^{\circ}$ \\
CF cut & 0.056 & 3.8 & $+$0.7 & $-$0.7 & $-$0.4$^{\circ}$ & $+$0.9 & $+$1.4 & $+$1.2 & $+$1.0 & $+$0.8 & $+$0.8 \\
FTU cut & 0.007 & 2.5 & $+$1.4 & $+$0.2$^{\circ}$ & $+$0.7$^{\circ}$ & $+$1.5 & $+$2.0 & $+$1.7 & $+$1.2 & $+$1.5 & $+$1.4 \\
recipient drops $S$ & 0.009 & 2.7 & $+$1.7 & $+$0.6$^{\circ}$ & $+$1.0$^{\circ}$ & $+$2.0 & $+$2.6 & $+$2.1 & $+$1.7 & $+$2.1 & $+$1.7 \\
re-sample, $\lambda=0.5$ & 0.009 & 2.7 & $+$1.7 & $-$0.0$^{\circ}$ & $+$0.9 & $+$1.6 & $+$1.8 & $+$1.6 & $+$1.1 & $+$0.9 & $+$1.0 \\
re-sample, $\lambda=1$ & 0.021 & 4.5 & $+$2.5 & $-$0.1$^{\circ}$ & $+$0.3$^{\circ}$ & $+$2.2 & $+$2.7 & $+$2.2 & $+$1.7 & $+$1.4 & $+$1.2 \\
TabFairGAN & 0.005 & 4.5 & $+$4.3 & $+$1.6$^{\circ}$ & $+$2.7 & $+$4.4 & $+$4.5 & $+$4.0 & $+$4.1 & $+$3.4 & $+$3.5 \\
\bottomrule
\end{tabular}

\end{table}

\begin{table}[h]
  \caption{The DemPar and CF cuts against noise, by generator family. Gap closed beyond noise (pp) for each recipient (RF, LR, GB) and cost measure, with AUC lost, gap closed and the noise share (the gap that noise of equal AUC cost closes, as a share of the gap the cut closes) for the random forest. DP families at $\varepsilon=1000$, where the placebo was run. $^{\circ}$: the 95\% bootstrap interval over dataset--attribute cases contains zero. DP-CTGAN's cuts change almost nothing at $\varepsilon=1000$ (0.01 AUC, 0.1\pp), so its shares are not shown. $^{\ddagger}$private-PGM on the publisher's graph, first role split of 10 datasets (it was not run on CDC Diabetes), random forest recipient and AUC matching only.}
  \label{tab:yardfamily}
  \scriptsize
  \begin{tabular}{@{}llrrrrrrrrr@{}}
\toprule
 & & & & & \multicolumn{3}{c}{matched on AUC} & \multicolumn{3}{c}{matched on macro-F1} \\
\cmidrule(lr){6-8}\cmidrule(l){9-11}
family & cut & AUC lost & closed (pp) & noise share & RF & LR & GB & RF & LR & GB \\
\midrule
GAN (DECAF) & DemPar & 0.16 & 10.8 & 88\% & $+$1.3 & $+$1.4 & $+$1.5 & $+$1.5 & $+$2.3 & $+$1.4 \\
 & CF & 0.08 & 8.0 & 83\% & $+$1.4 & $+$2.1$^{\circ}$ & $+$3.0 & $+$1.9 & $+$3.5 & $+$3.1 \\
\addlinespace
CTGAN & DemPar & 0.15 & 5.9 & 124\% & $-$1.4 & $-$3.5 & $-$3.5 & $-$1.0$^{\circ}$ & $-$0.7$^{\circ}$ & $-$0.6$^{\circ}$ \\
 & CF & 0.05 & 3.5 & 92\% & $+$0.3$^{\circ}$ & $-$3.0 & $-$2.4 & $+$0.2$^{\circ}$ & $+$0.3$^{\circ}$ & $+$0.5$^{\circ}$ \\
\addlinespace
Diffusion & DemPar & 0.23 & 7.4 & 96\% & $+$0.3$^{\circ}$ & $+$0.1$^{\circ}$ & $+$0.0$^{\circ}$ & $+$0.1$^{\circ}$ & $+$0.8$^{\circ}$ & $+$0.4$^{\circ}$ \\
 & CF & 0.09 & 5.4 & 75\% & $+$1.3 & $-$1.0$^{\circ}$ & $-$0.9$^{\circ}$ & $+$1.2 & $+$2.1 & $+$1.7 \\
\addlinespace
TabPFN & DemPar & 0.26 & 7.3 & 98\% & $+$0.1$^{\circ}$ & $-$0.1$^{\circ}$ & $-$0.0$^{\circ}$ & $-$0.1$^{\circ}$ & $+$0.7 & $+$0.7 \\
 & CF & 0.10 & 4.7 & 82\% & $+$0.8$^{\circ}$ & $-$1.5 & $-$1.1$^{\circ}$ & $+$0.9$^{\circ}$ & $+$2.1 & $+$1.9 \\
\addlinespace
DP-GAN & DemPar & 0.19 & 5.2 & 98\% & $+$0.1$^{\circ}$ & $+$0.3$^{\circ}$ & $-$0.0$^{\circ}$ & $+$0.5 & $+$0.6$^{\circ}$ & $+$0.4 \\
 & CF & 0.06 & 1.9 & 142\% & $-$0.8$^{\circ}$ & $-$1.3$^{\circ}$ & $-$1.3 & $+$0.6$^{\circ}$ & $+$1.4 & $+$1.2 \\
\addlinespace
DP-Diffusion & DemPar & 0.20 & 6.9 & 88\% & $+$0.9 & $-$0.2$^{\circ}$ & $+$0.2$^{\circ}$ & $+$0.6$^{\circ}$ & $+$0.2$^{\circ}$ & $+$0.6 \\
 & CF & 0.08 & 4.7 & 71\% & $+$1.4 & $-$0.5$^{\circ}$ & $+$0.5$^{\circ}$ & $+$1.1 & $+$1.1 & $+$1.4 \\
\addlinespace
DP-CTGAN & DemPar & 0.01 & 0.1 & -- & $-$0.5 & $+$0.0$^{\circ}$ & $-$0.6$^{\circ}$ & $-$0.4 & $+$0.1$^{\circ}$ & $-$0.5$^{\circ}$ \\
 & CF & 0.01 & 0.1 & -- & $-$0.2$^{\circ}$ & $-$0.3$^{\circ}$ & $-$0.8 & $+$0.0$^{\circ}$ & $+$0.1$^{\circ}$ & $-$0.4$^{\circ}$ \\
\addlinespace
MST, PrivBayes, PrivSyn & DemPar & 0.07 & 4.0 & 77\% & $+$0.9 & $-$0.8 & $-$0.3$^{\circ}$ & $+$0.9 & $+$0.7$^{\circ}$ & $+$0.9 \\
 & CF & 0.03 & 3.5 & 71\% & $+$1.0 & $-$0.4$^{\circ}$ & $-$0.2$^{\circ}$ & $+$1.1 & $+$1.2 & $+$0.9 \\
\addlinespace
private-PGM$^{\ddagger}$ & DemPar & 0.24 & 8.1 & 94\% & $+$0.5$^{\circ}$ & -- & -- & -- & -- & -- \\
 & CF & 0.04 & 3.9 & 52\% & $+$1.9 & -- & -- & -- & -- & -- \\
\bottomrule
\end{tabular}

\end{table}

\section{The best DemPar cut a correct graph allows}
\label{app:bound}

For each dataset, role split and seed, we split the real training rows 70/30 into a search set and a validation set. The candidates are every column except the outcome and the split's protected attributes, so a feature the main graph does not draw as a parent of $Y$ may be chosen, as another graph might draw it. Each protected attribute is binarised as in the paper. Starting from the empty set $K$, we try each candidate $f$, fit gradient boosting on the search set to predict each protected attribute from $K\cup\{f\}$, and discard $f$ if any of them is predicted on the validation set with an AUC above 0.55. Among the remaining candidates we add the one whose $K\cup\{f\}$ gives the highest validation AUC for $Y$, and we stop when no candidate remains or the gain is below 0.002. The final $K$ is scored like the oracle: a random forest on all the real training rows using only $K$, evaluated on the real held-out people. The search is greedy, so it gives a lower bound on the best such set, and the 0.55 threshold admits weak dependence, so the set's real gap is not exactly zero. Table~\ref{tab:bound} gives the result per table. The search also surfaces dependences the main graphs miss, which a correct graph would also have to cut: in the California census income data, age predicts place of birth and Hispanic origin, so even the oracle's DemPar cut leaves real people a 13\pp{} gap in each, invisible to a recipient who audits only the release \cite{eitan2022fair}. The best sets gain from features the main graphs tie to $S$ and the data ties only weakly. In the CDC Diabetes data, for example, high cholesterol and heavy drinking, drawn as effects of sex and income, predict diabetes together with stroke at an AUC of 0.70 and predict no protected attribute above 0.55. With an admissible set, such a search keeps far more: \citet{galhotra2022causal} select, by tests of conditional independence, the features that keep a classifier's predictions independent of $S$ given the admissible features, and lose little accuracy, much as our CF cuts do.

\begin{table}[h]
  \caption{\textbf{(a) The main graphs' DemPar cut against the best feature set that predicts no protected attribute above AUC 0.55,} means over 3 role splits and 5 seeds. Kept: features the recipient can use. $S$-AUC: the highest AUC with which the kept features predict a protected attribute (validation rows); the main graphs draw every kept feature as independent of $S$. Gap: the largest parity gap over the split's protected attributes, in pp, on real held-out people. \textbf{(b) Features kept against AUC,} one point per table and role split, with least-squares lines. Each kept feature adds about 0.05 AUC for the DemPar cut and 0.06 for the best set, so the two lines have nearly the same slope, and the best set gains mainly by keeping more features (2.0 against 1.3 on average), not by keeping better ones.}
  \label{tab:bound}
  \label{fig:bound}
  \begin{minipage}[c]{0.65\textwidth}
    \centering\scriptsize (a)\\[2pt]
    \resizebox{\linewidth}{!}{\begin{tabular}{@{}lrrrrrrrr@{}}
\toprule
 & every parent & \multicolumn{4}{c}{main graph's DemPar cut} & \multicolumn{3}{c}{best nearly $S$-independent set} \\
\cmidrule(lr){3-6}\cmidrule(l){7-9}
dataset & AUC & kept & AUC & $S$-AUC & gap & kept & AUC & gap \\
\midrule
ACSIncome-CA & 0.87 & 1.7 & 0.68 & 0.58 & 9.2 & 0.7 & 0.58 & 1.0 \\
ACSIncome-TX & 0.86 & 1.7 & 0.67 & 0.56 & 0.2 & 0.6 & 0.57 & 0.9 \\
ACSPubCov-CA & 0.71 & 1.3 & 0.56 & 0.59 & 1.4 & 1.9 & 0.58 & 3.0 \\
ACSPubCov-TX & 0.78 & 1.3 & 0.61 & 0.57 & 1.0 & 2.2 & 0.65 & 3.2 \\
Adult & 0.85 & 0.3 & 0.51 & 0.51 & 0.0 & 1.7 & 0.70 & 2.3 \\
CDC Diabetes & 0.77 & 0.3 & 0.55 & 0.51 & 0.0 & 3.3 & 0.70 & 0.0 \\
COMPAS & 0.70 & 0.7 & 0.55 & 0.55 & 6.0 & 1.9 & 0.55 & 7.9 \\
HMDA-CA & 0.78 & 1.7 & 0.56 & 0.53 & 0.0 & 2.3 & 0.63 & 0.3 \\
HMDA-TX & 0.80 & 1.7 & 0.57 & 0.54 & 0.0 & 2.2 & 0.65 & 0.3 \\
SBO & 0.94 & 1.0 & 0.52 & 0.61 & 3.8 & 2.8 & 0.67 & 6.0 \\
SNAKE & 0.72 & 2.3 & 0.61 & 0.70 & 3.0 & 2.6 & 0.58 & 1.8 \\
\midrule
mean & 0.80 & 1.3 & 0.58 & 0.57 & 2.2 & 2.0 & 0.63 & 2.5 \\
\bottomrule
\end{tabular}
}
  \end{minipage}\hfill
  \begin{minipage}[c]{0.33\textwidth}
    \centering\scriptsize (b)\\[2pt]
    \includegraphics[width=\linewidth]{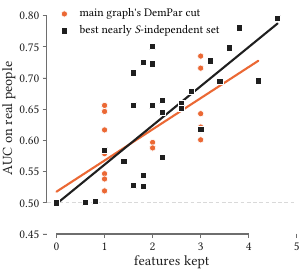}
  \end{minipage}
\end{table}

\section{The case study: other cuts and the 0.5 threshold}
\label{app:hmda}

At the 0.5 threshold the recipient approves about 93\% of the real applicants, more than the lenders did (84\% in California and 86\% in Texas), so every group's rate sits in the nineties and the gaps are small (Table~\ref{tab:hmda05}). There, over the four fixed-graph generators, the CF cut removes 7, 11 or 14 of approval's 16 parents under \textsf{Sex-broad}, \textsf{ECOA} and \textsf{Race-narrow}, and the recipient's AUC falls from 0.72 to 0.71, 0.64 or 0.63, about what the oracle loses; no declaration's cut closes more than half a point beyond noise of its cost.

Section~\ref{sec:case} instead reads each release the way a lender would use it: the recipient's random forest, trained on the release as before, approves the same share of the real held-out applicants that the lenders approved in the training rows, highest scores first, with ties broken at random. The placebo is rebuilt on each declaration's unedited release and read at the same rate, matched on AUC. Tables~\ref{tab:hmda} and~\ref{tab:hmdarate} give the diffusion and TabPFN releases, the two fixed-graph generators whose cuts follow the oracle most closely (\S\ref{sec:forecast}); at this rate the gaps of DECAF's GAN and the CTGAN port vary by up to 15\pp{} from seed to seed, against at most 3\pp{} for diffusion and TabPFN, so their means say little. Black and Asian applicants are compared with White applicants directly; the cuts and the placebo still treat race as White against all others. The oracle on the \textsf{ECOA} declaration gives a Hispanic gap of 3.4\pp{} at this rate, against 4.0 for a random forest on every column, so the declaration barely narrows that gap, and the two releases widen it. \textsf{Sex-broad}, which does not protect race, narrows the Black--White gap to about 5\pp{} at an AUC of 0.77, about 4\pp{} beyond noise of its cost.

\begin{table}[h]
  \caption{\textbf{Every cut at the lenders' approval rate.} HMDA 2018, California and Texas, the diffusion and TabPFN releases, random forest recipient, 5 seeds each. Gaps are absolute parity gaps on the real held-out applicants when the recipient approves the same share as the lenders did, averaged over seeds, so they can exceed the gap between mean rates in Table~\ref{tab:hmda}; race compares White applicants with all others. The first row is the lenders' own decisions on the same applicants. $\beta$ is the gap closed beyond label noise of the same AUC cost, read at the same rate; a negative $\beta$ means noise of that cost would have closed more.}
  \label{tab:hmdarate}
  \small
  \begin{tabular}{@{}lrrrrrrr@{}}
\toprule
 & & \multicolumn{3}{c}{gap at the lenders' rate (pp)} & \multicolumn{3}{c}{$\beta$ at the lenders' rate (pp)} \\
\cmidrule(lr){3-5}\cmidrule(l){6-8}
declaration and cut & AUC & race & ethn. & sex & race & ethn. & sex \\
\midrule
lenders' own decisions & & 3.4 & 2.9 & 1.6 & & & \\
unedited release & 0.77 & 3.5 & 3.4 & 2.1 &  &  &  \\
\addlinespace
\textsf{ECOA}, CF & 0.67 & 2.2 & 6.4 & 1.0 & $-$0.7 & $-$5.2 & $+$0.1 \\
\textsf{Sex-broad}, CF & 0.77 & -- & -- & 1.3 & -- & -- & $+$0.5 \\
\textsf{Race-narrow}, CF & 0.66 & 2.3 & 5.8 & -- & $-$0.9 & $-$4.7 & -- \\
\addlinespace
\textsf{ECOA}, DemPar & 0.54 & 2.1 & 2.0 & 1.6 & $-$0.5 & $-$1.1 & $-$0.8 \\
\textsf{Sex-broad}, DemPar & 0.56 & -- & -- & 0.9 & -- & -- & $+$0.2 \\
\textsf{Race-narrow}, DemPar & 0.55 & 1.6 & 1.2 & -- & $-$0.3 & $-$0.5 & -- \\
\bottomrule
\end{tabular}

\end{table}

\begin{table}[h]
  \caption{\textbf{The case study at the 0.5 threshold.} HMDA 2018, California and Texas, the four fixed-graph generators, random forest recipient, 5 seeds. Loan type is conventional or insured by a government programme (FHA, VA or USDA); a jumbo loan exceeds the size limit for loans that Fannie Mae and Freddie Mac buy. The CF cut removes 7 to 14 of approval's 16 parents depending on the declaration; DemPar removes 13 to 16 under any of them (App.~\ref{app:graphs} draws all three). Gaps are parity gaps on real applicants at the 0.5 threshold, where the recipient approves about 93\% of them, in pp; race compares White applicants with all others. $\beta$ is the gap closed beyond label noise matched on macro-F1.}
  \label{tab:hmda05}
  \small
  \setlength{\tabcolsep}{4pt}
  \begin{tabularx}{\textwidth}{@{}>{\raggedright\arraybackslash}p{0.12\textwidth}>{\raggedright\arraybackslash}p{0.15\textwidth}>{\raggedright\arraybackslash}Xrrrrrr@{}}
    \toprule
    & & & & & \multicolumn{3}{c}{gap (pp)} & \\
    \cmidrule(lr){6-8}
    declaration & protected & admissible & CF cuts & AUC & race & ethn. & sex & $\beta$ \\
    \midrule
    no cut & -- & -- & 0 & 0.72 & 1.7 & 3.9 & 2.3 & -- \\
    \textsf{ECOA} & sex, race, ethnicity, age & income, debt-to-income ratio, loan-to-value ratio, loan amount, loan term & 11 & 0.64 & 1.4 & 3.3 & 1.0 & $-0.4$ \\
    \textsf{Sex-broad} & sex & the five above, plus loan type, loan purpose and jumbo loan & 7 & 0.71 & -- & -- & 1.5 & $+0.4$ \\
    \textsf{Race-narrow} & race, ethnicity & debt-to-income and loan-to-value ratios & 14 & 0.63 & 1.9 & 3.0 & -- & $-1.0$ \\
    \addlinespace
    DemPar, any & & & 13--16 & 0.56 & 1.0--1.3 & 0.9--1.1 & 0.5--0.7 & $\le{+0.4}$ \\
    \bottomrule
  \end{tabularx}
\end{table}

\section{Admissibility reversal in public coverage}
\label{app:pubcov}

In the census data on public health coverage (whether a low-income person under 65 has public insurance such as Medicaid), disability makes many people eligible; two of our declarations admit it and the third protects it. Under the third, the CF cut closes the disability gap from 42 to 6\pp{} and lowers the AUC from 0.68 to 0.56 by erasing the eligibility rule: a researcher studying coverage with the release would find disability barely matters. The table records neither reading; only the declaration tells a recipient which was made.

\end{document}